%% file: main.tex
\pdfoutput=1
\documentclass[11pt, logo, onecolumn, copyright]{minimax}
\usepackage[authoryear, sort&compress, round]{natbib}
\usepackage{booktabs}
\usepackage{multirow}
\usepackage{array}
\usepackage{float}
\usepackage{adjustbox}
\usepackage{algorithm}
\usepackage[noend]{algpseudocode}
\usepackage{cleveref}
\usepackage{placeins}
\usepackage{amsmath,amssymb}
\usepackage{xurl}
\usepackage{etoolbox}
\input{math_commands.tex}

\input{macros.tex}
\title{MGraph: A Multi-Level Graph-Based System for Observing, Diagnosing, and Simulating Large-Scale LLM Training}
\shorttitle{MGraph: Multi-Level Graph-Based Observation, Diagnosis, and Simulation of LLM Training}
\reportnumber{}
\paperurl{}
\correspondingauthor{}
\author[1,*]{Yulong~Ao}
\author[1,*]{Qingliang~Zhang}
\author[1,2]{Weitao~Li}
\author[1]{Ke~Yang}
\author[1]{Yufeng~Yang}
\author[1]{Shaopu~Song}
\author[1]{Da~Chen}
\author[1]{Xingyi~Han}
\author[1]{Shun~Yao}
\author[1]{Xingchuan~Gu}
\author[1]{Yuze~Wenren}
\author[1]{Zhenhua~Fan}
\author[1]{Xiangjun~Song}
\author[1,3]{Zihang~Ma}
\author[1]{Gengxin~Li}
\author[1]{Songlin~Wu}
\author[1]{Mingliang~Tao}
\author[1]{Huiyang~Li}
\author[1]{Lai~Yuan}
\author[1]{Xunhao~Lai}
\author[1]{Haohai~Sun}
\author[1]{Pengyu~Zhao}

\affil[1]{MiniMax}
\affil[2]{Peking University}
\affil[3]{Tsinghua University}
\affil[*]{\textit{Equal contribution}}
\hypersetup{pdftitle={MGraph: A Multi-Level Graph-Based System for Observing, Diagnosing, and Simulating Large-Scale LLM Training}, pdfauthor={Yulong Ao, Qingliang Zhang, Weitao Li, Ke Yang, Yufeng Yang, Shaopu Song, Da Chen, Xingyi Han, Shun Yao, Xingchuan Gu, Yuze Wenren, Zhenhua Fan, Xiangjun Song, Zihang Ma, Gengxin Li, Songlin Wu, Mingliang Tao, Huiyang Li, Lai Yuan, Xunhao Lai, Haohai Sun, Pengyu Zhao}}

\begin{abstract}
\input{sections/abstract}

\end{abstract}

\begin{document}
\sloppy
\maketitle

\hypersetup{linkcolor=black, urlcolor=black, citecolor=black}
\makeatletter
\renewcommand*\l@subsection{\@dottedtocline{2}{1.5em}{2.3em}}
\renewcommand*\l@subsubsection{\@dottedtocline{3}{3.8em}{3.2em}}
\makeatother
\begingroup
\color{black}
\setlength{\parskip}{5pt}
\tableofcontents
\endgroup
\clearpage

\hypersetup{linkcolor=blue!60!black, urlcolor=blue!60!black, citecolor=blue!60!black}
\color{black}

\input{sections/introduction}

\input{sections/foundation}

\input{sections/capabilities}

\input{sections/implementation}
\input{sections/evaluation}
\input{sections/related_work}

\input{sections/conclusion}

\bibliography{references}

\appendix
\input{sections/appendix}
\end{document}

%% file: math_commands.tex
\usepackage{amsmath,amsfonts,bm}

\def\eqref#1{equation~\ref{#1}}
\def\1{\bm{1}}

\DeclareMathAlphabet{\mathsfit}{\encodingdefault}{\sfdefault}{m}{sl}
\SetMathAlphabet{\mathsfit}{bold}{\encodingdefault}{\sfdefault}{bx}{n}

%% file: macros.tex
\def\eqref#1{\textup{(\ref{#1})}}
\newcommand{\code}[1]{\texttt{#1}}
\newcommand{\fig}[3][tbp]{\begin{figure}[#1]\centering\includegraphics{figures/fig-#2.pdf}\caption{#3}\label{fig:#2}\end{figure}}
\newcolumntype{C}{>{\centering\arraybackslash}X}
\algrenewcommand\algorithmiccomment[1]{\hfill{\small$\triangleright$ #1}}
\AtBeginEnvironment{algorithmic}{\small}
\makeatletter
\providecommand{\theHALG@line}{}
\renewcommand{\theHALG@line}{\arabic{algorithm}.\arabic{ALG@line}}
\makeatother
\newcommand{\AlgPhase}[1]{\Statex\vspace{-0.4ex}\Statex\hspace{-\algorithmicindent}\textbf{#1}}
\newcommand{\AlgSep}{\Statex\hspace{-\algorithmicindent}\rule[0.5ex]{\dimexpr\linewidth+\algorithmicindent\relax}{0.3pt}}
\providecommand{\pred}{}
\renewcommand{\pred}{\operatorname{pred}}


\newcommand{\shorttitle}[1]{\AtBeginDocument{\fancyhead[C]{\footerfont #1}}}

%% file: sections/abstract.tex
In large-scale LLM training, distributed synchronization and concurrent streams make it hard to tell what truly limits end-to-end performance: delays propagate across devices, while local speedups often fail to shorten step time. Meanwhile, disconnected workload, framework, and hardware measurements obscure whether slowdowns stem from load skew, execution stalls, or hardware faults. Existing tools sit at two extremes: kernel tracers are too heavy for continuous production use and lack end-to-end dependency context, whereas coarse stage-level models miss fine-grained overlap. We present MGraph, a system that unifies lightweight runtime observability with multi-level dependency-graph modeling. Exploiting the static schedule of synchronous training, MGraph compiles job configurations and framework semantics into an all-rank dependency graph (PipelineIR and OperationIR). At runtime, MGraph collects workload metrics, operation-level event traces, kernel and call-stack traces (KernelIR), and hardware telemetry, aligning them onto the same graph via semantic identities, submission order, and a shared clock. A single critical-path timing model separates execution time, host launch delays, and wait delays, supporting bottleneck observation, root-cause diagnosis, and what-if simulation. Deployed across production training and daily development, MGraph has guided optimizations that raise per-GPU effective TFLOPs by over 15\% cumulatively, while pre-deployment simulation correctly predicts whether each change helps in all five evaluated comparisons. In two live production slowdown incidents, diagnosis isolates each fault to a single machine, distinguishing GPU clock throttling from host-side interrupt stalls. With pattern reuse across symmetric ranks, MGraph compiles 100K-GPU all-rank dependency graphs in 41.8\,s using 7.4\,MB. In large-scale production runs, sampling every 20 steps adds under 0.1\% end-to-end overhead, and on-demand binding keeps single-step diagnosis to tens of seconds.

%% file: sections/introduction.tex
\section{Introduction}\label{sec:intro}

\begin{figure}[!htb]\centering\includegraphics{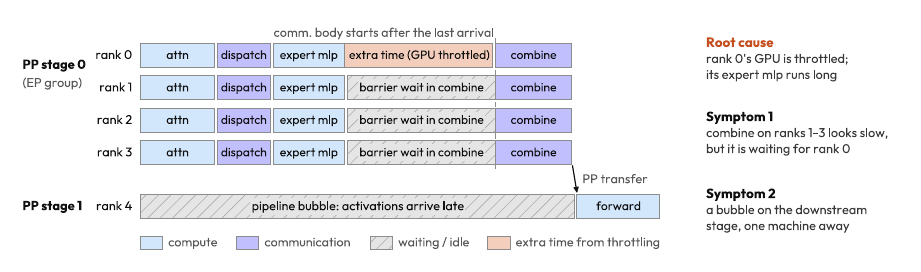}\caption{Cascading symptoms of one throttled GPU. The slower expert MLP on rank~0 stretches the combine on ranks~1--3 with barrier wait time and triggers pipeline bubbles in the downstream PP stage.}\label{fig:symptom}\end{figure}

Large-scale LLM training now spans tens of thousands of GPUs~\citep{megascale,bytescale,llama3}, where hardware degradation and performance anomalies are routine~\citep{acme,metarel}. In such tightly coupled execution, a slowdown rarely originates where its symptoms appear. Consider Figure~\ref{fig:symptom}: when clock throttling slows the expert MLP on rank~0, peer ranks in its expert-parallel (EP) group appear to spend extra time in the following MoE combine. Their network transfer did not slow down; they are simply waiting at the collective barrier for rank~0. That delay then starves the downstream pipeline-parallel (PP) stage of activations, showing up there as pipeline bubbles. From almost any single GPU's timeline, the job looks communication-bound or bubble-heavy; the real culprit is one throttled GPU on another machine.

Operating and optimizing training clusters at this scale comes down to three recurring questions.
\emph{Where does step time go?} A single step spans thousands of ranks, multiple PP stages, and concurrent GPU streams, so any individual rank's timeline gives only a partial local view of pipeline bubbles, exposed communication, and compute or launch overheads.
\emph{What limits performance?} Asymmetric load skew and fail-slow faults such as thermal throttling or host-side interference degrade throughput without crashing the job~\citep{greyhound,flare,metarel}, and their delays propagate across collectives and PP stages. Simply flagging the slowest operations or ranks therefore often points to healthy peers waiting at barriers rather than the true culprit.
\emph{Will a candidate optimization pay off?} Testing code or schedule changes on thousands of GPUs is expensive, yet speeding up work off the critical path often yields no step-time gain once the next barrier absorbs the slack.
Despite their different goals, all three questions depend on knowing \emph{who waits for whom}: within each rank through pipeline scheduling, dataflow, and stream order, and across ranks through PP transfers and collectives over tensor-, context-, expert-, and data-parallel (TP, CP, EP, DP) groups.

Existing tools capture only part of this dependency structure. Trace-driven analyzers reconstruct execution graphs from runtime profiles for what-if replay~\citep{daydream,dpro,lumos}, but they require complete kernel-level traces whose overhead rules out continuous production collection. When microbatches and GPU streams interleave, many unrelated activities occur back-to-back while actual causal links are sparse; a dropped event or sub-millisecond clock skew can therefore break the inferred graph. Hand-coded analytical models go to the other extreme~\citep{stragglers}. They encode framework parallelism rules and run on lightweight production timings, but stop at coarse stage-level passes and miss intra-stage stream interleaving, MoE collectives, and host-side launch delays. Worse, trace visualization, straggler detection, and performance simulation usually live in separate tools with incompatible data models~\citep{hta,holmes,greyhound,simai}, so output from one workflow cannot feed into another.

We build MGraph, co-designing lightweight observability instrumentation with multi-level dependency-graph modeling and analysis to bring these workflows onto one shared representation. Our key observation is that \textbf{under the static schedule of synchronous training, the job configuration and framework execution semantics fix the operation-level dependency structure before execution begins}; only node timings vary from step to step. This property is framework-agnostic and holds broadly across synchronous training frameworks with static schedules; we instantiate it on Megatron-LM~\citep{megatron2021} in production while keeping the graph core decoupled from framework-specific rules (Section~\ref{sec:impl}). MGraph therefore \emph{compiles structure first and binds timing afterward}. Ahead of analysis, it compiles an all-rank execution dependency graph from the job configuration and declarative operation definitions. Because symmetric ranks execute identical graphs, MGraph stores each unique per-rank structure once as a reusable pattern, keeping compilation cost nearly independent of cluster size. This enables MGraph to scale to 100K-GPU all-rank dependency graphs (276.7\,M graph nodes), compiling them in 41.8\,s with 7.4\,MB of storage (Sections~\ref{sec:graph} and~\ref{sec:eval-cost}). At analysis time, it binds workload counters, production operation timings from EventTracker, lightweight kernel traces from KernelTracker (device-event and kernel tracers embedded in the training runtime; Section~\ref{sec:impl}), and hardware telemetry onto the same graph nodes via semantic identity, submission order, and a rate-corrected shared clock (Section~\ref{sec:align}). Keeping the full topology resident in megabytes also enables on-demand binding during diagnosis, loading timings only for the thousands of visited blocking nodes and their peers rather than tens of millions of graph nodes up front (Section~\ref{sec:engineering}).

On this aligned graph, MGraph uses one \emph{dependency timing model} to explain step time (Section~\ref{sec:cap-model}). Once its upstream dependencies finish, an operation first waits through a \emph{start gap} (e.g., host launch delay or a CPU stall) and then runs on the GPU for its \emph{duration}. For synchronous collectives, a group \emph{rendezvous} splits each rank's interval at the last arriver into early-arrival \emph{barrier wait} and actual \emph{communication body} without materializing quadratic pairwise edges (Section~\ref{sec:graph-edges}). The total step time is simply the longest chain of start gaps and durations across the resulting graph. By separating barrier and upstream waits, host launch delays, and GPU execution time, this model supports three composable capabilities (Figure~\ref{fig:arch}):
\begin{itemize}
\item \emph{Observation} breaks down step time along true dependency paths rather than isolated per-rank timelines, attributing pipeline bubbles, critical-path time, and unhidden communication to specific operations.
\item \emph{Diagnosis} backtracks from a slow step along blocking dependencies and compares each suspect operation against peers doing the same work. Comparing durations and start gaps separates downstream waiting from the operations that introduce delays. Aligned workload, framework, and hardware evidence then helps identify the underlying factors limiting end-to-end performance, including GPU slowdowns and host-side stalls.
\item \emph{Simulation} screens code or schedule changes without using cluster time. It edits target node durations or graph topology, replays the graph while keeping measured timings on untouched nodes, and compares the result against an identically replayed baseline to measure the net speedup.
\end{itemize}
Because all three capabilities share the same graph and bound execution format, their outputs feed directly into one another in a closed loop (Section~\ref{sec:cap}). For example, in Case~1 of our evaluation, tracing a mismatch between simulated and deployed gains across aligned graph layers exposed unexpected GPU power throttling; mitigating it delivered an additional $\sim$2.6\% speedup.

\fig{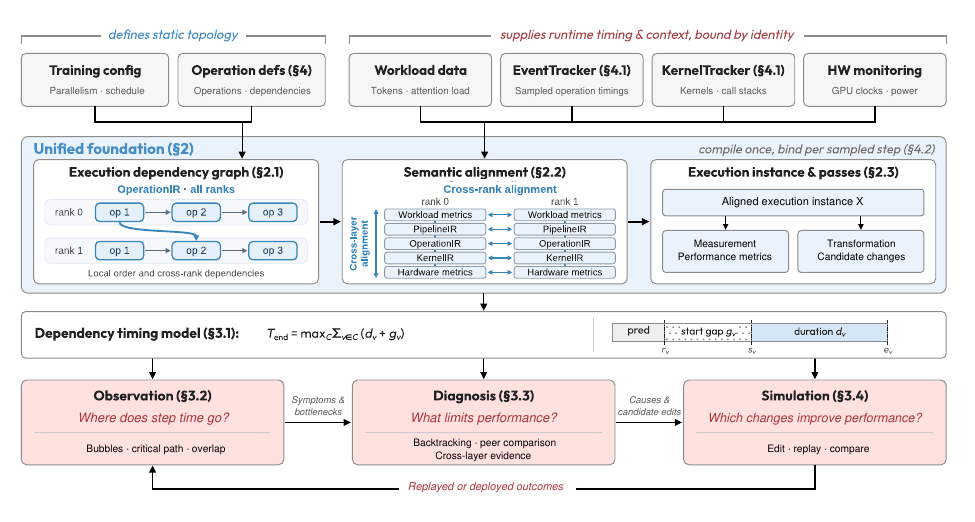}{Architecture of MGraph. Static specifications compile an all-rank dependency graph ahead of execution. Runtime telemetry binds to this fixed topology for each sampled step, forming an immutable execution instance $X$. Built on a shared dependency timing model, observation reveals where step time is spent, diagnosis identifies the factors limiting performance, and simulation evaluates candidate improvements. Replayed instances and measurements from deployed changes feed back into observation, closing the optimization loop.}

MGraph is widely deployed across our large-scale production LLM training runs and day-to-day development, and we evaluate it on live internal workloads (Section~\ref{sec:eval}). The four independently quantified optimizations detailed in this paper already lift per-GPU effective TFLOPs by over 15\% ($\sim$16\% combined across the evaluated workloads), with additional production optimizations---including Muon compute load balancing, microbatch load balancing, and PP bubble optimization---compounding further gains. Across all five pre- and post-deployment comparisons (three techniques across four jobs, including a zero-gain case), simulation predicts the right direction with a mean absolute difference of $\sim$1.9 percentage points. In two live regressions spanning hundreds and thousands of GPUs, diagnosis isolates a throttled GPU and a host-CPU interrupt storm to a single machine---both confirmed by cluster operators---finishing in tens of seconds on steps sampled at under 0.1\% end-to-end overhead (Figure~\ref{fig:diagnosis-scaling}); under controlled clock-locking injections causing 2.4\%--126.0\% slowdowns, the degraded host ranks first in every case.

In summary, we make three contributions:
\begin{enumerate}
\item \emph{Compile-first dependency graph and deterministic multi-layer alignment.} We statically compile an all-rank operation-level dependency graph with per-rank pattern reuse (capable of compiling 100K-GPU all-rank dependency graphs of 276.7\,M graph nodes in 41.8\,s with 7.4\,MB of storage) and bind workload counters, production-sampled operation timings, sampled or on-demand kernel traces, and hardware telemetry onto the same nodes via semantic identity, submission-order kernel attribution, and a rate-corrected shared clock (Sections~\ref{sec:base} and~\ref{sec:impl}).
\item \emph{Unified timing model for observation, diagnosis, and simulation.} Built on per-node durations, explicit start gaps, and collective rendezvous splitting, one timing model supports three composable analyses: critical-path and overlap observation (separating transfer time from barrier waits), on-demand root-cause diagnosis that traces performance-limiting factors across layers, including GPU slowdowns and host-CPU launch stalls, and gap-preserving symmetric replay for accurate what-if screening (Sections~\ref{sec:cap} and~\ref{sec:impl}).
\item \emph{Cluster-scale production validation.} On live multi-thousand-GPU workloads, we show that MGraph's closed loop drives over 15\% cumulative per-GPU effective-TFLOPs gains in production, localizes live GPU and host-CPU regressions to a single machine within tens of seconds, and validates each replay mechanism through pre-deployment comparisons and ablations (Section~\ref{sec:eval}).
\end{enumerate}

%% file: sections/foundation.tex
\section{Foundation: a compiled and aligned dependency graph}\label{sec:base}

To turn ``compile structure first, bind timing afterward'' into a practical system across thousands of GPUs, MGraph processes each sampled step in three stages (Figure~\ref{fig:arch}). First, without reading runtime traces, it compiles an all-rank \emph{execution dependency graph} from the training configuration and declarative operation definitions, fixing what work exists and who waits for whom (Section~\ref{sec:graph}). Second, at analysis time, \emph{semantic alignment} binds heterogeneous, multi-clock runtime records onto the matching graph nodes across ranks and system layers (Section~\ref{sec:align}). Third, the compiled graph and bound records are combined into an immutable \emph{execution instance}, over which read-only measurement passes and copy-on-write transformation passes provide a uniform interface for higher-level analyses (Section~\ref{sec:pass}).

\subsection{Execution dependency graph}\label{sec:graph}

MGraph models a training step explicitly as a directed acyclic \emph{execution dependency graph}, where nodes are units of work and directed edges encode ordering constraints that must hold before a successor starts. Crucially, these edges cannot be reliably recovered from raw timelines, which record when activities run rather than why one waited for another. Take the combined 1F1B schedule for MoE models (Figure~\ref{fig:1f1b}): each steady-state scheduling unit fuses one microbatch's forward pass with another's backward pass (e.g., F5$\cdot$B2), interleaving their operations across compute and communication streams. If B2's MoE combine slows down, it delays B2's expert MLP through intra-rank dataflow, and at the same time delays F5's dispatch (and therefore F5's expert MLP) through serialization on the communication stream. On the compute stream alone, this cross-microbatch coupling shows up only as an unexplained idle gap, before propagating to downstream PP stages and eventually stalling peer DP replicas at gradient reduction. Trying to recover such edges from runtime timestamps is brittle for two reasons. First, under multi-stream interleaving, unrelated operations frequently run back-to-back while true causal links span different streams or ranks, so timestamp proximity cannot reliably tell real dependencies from coincidence. Second, building the graph from traces couples topology to telemetry quality: a single dropped event can break a dependency chain, and slight inter-rank clock skew can mis-pair cross-rank sends and receives. MGraph therefore derives the dependency graph statically from framework semantics, decoupling topology from runtime timing: if a timing record is missing or noisy, it stays an unresolved attribute on an existing node instead of corrupting the graph structure. Below, we detail the graph's node granularities (Section~\ref{sec:graph-levels}), five waiting mechanisms (Section~\ref{sec:graph-edges}), and compilation procedure (Section~\ref{sec:graph-compile}).

\fig[!htb]{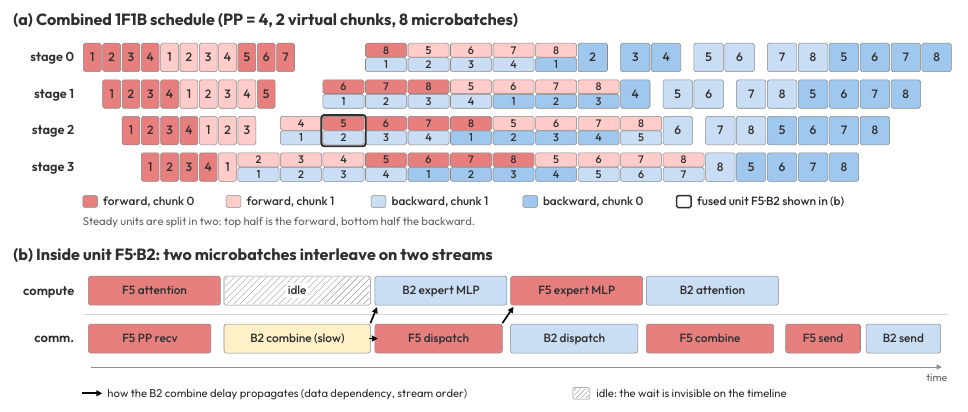}{Coupling of two microbatches in the combined 1F1B schedule. Inside scheduling unit F5$\cdot$B2, the delay of B2's combine propagates through intra-rank dataflow and stream order, and appears on the compute stream only as an idle period.}

\subsubsection{Three IR levels}\label{sec:graph-levels}

To resolve intra-stage concurrency without paying continuous kernel-tracing overhead, MGraph links three intermediate representation (IR) levels top-down:
\begin{itemize}
\item \emph{PipelineIR} models the high-level pipeline schedule. Its nodes are \emph{scheduling units}---a microbatch's forward or backward pass on one model chunk, or a fused forward--backward pair under combined 1F1B---along with step-level operations such as vision encoding, gradient reduction, and optimizer updates.
\item \emph{OperationIR} expands each scheduling unit into module-level \emph{operations} (such as attention, MoE dispatch, expert MLP, and MoE combine) and serves as MGraph's primary analysis level. Each node is timed in production by EventTracker (Section~\ref{sec:tracker}) and carries explicit coordinates for rank, microbatch, model chunk, model layer, device stream, and owning scheduling unit. To keep continuous collection lightweight, collectives nested inside composite operators (e.g., TP or CP inside attention) are not instrumented separately (Section~\ref{sec:limitations}).
\item \emph{KernelIR} captures low-level device activities (GPU kernels, memory copies, and memory sets) linked by intra-stream launch order and cross-stream event waits. Unlike PipelineIR and OperationIR, whose structure is fixed during compilation, exact kernel sequences depend on operator libraries, autotuning, and runtime dispatch. KernelIR is captured via per-step sampling or on-demand collection by KernelTracker (Section~\ref{sec:tracker}) and attached during cross-level alignment (Section~\ref{sec:align-vertical}).
\end{itemize}

\subsubsection{Dependency types and collective rendezvous}\label{sec:graph-edges}

Between OperationIR nodes, waiting arises from five mechanisms (Figure~\ref{fig:edges}). MGraph encodes the first four as typed directed edges whose label states why the successor had to wait: \emph{intra-rank dataflow} (consuming tensors produced by the predecessor), \emph{stream order} (sequential execution on the same device stream), \emph{cross-stream wait} (synchronizing on a device event recorded on another stream), and \emph{cross-rank transfer} (receiving activations or gradients from an adjacent PP stage). When multiple constraints connect the same pair of nodes, the compiler keeps the most informative edge, prioritizing intra-rank dataflow over stream order.

\fig[!htb]{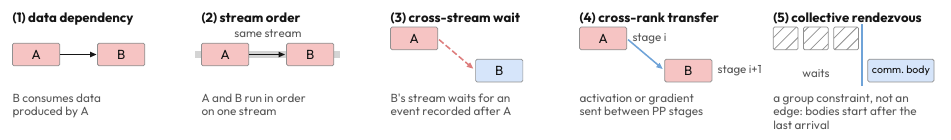}{The five kinds of dependencies in the execution dependency graph: four typed edges, and the collective rendezvous as a group constraint.}

The fifth mechanism is the \emph{collective rendezvous}: data transfer in a synchronous collective cannot proceed until every participating rank arrives. Rather than materializing dense pairwise edges across the group, MGraph models this constraint explicitly as a group rendezvous. In production, each participating rank $p \in K$ of a collective group $K$ records only its local GPU execution interval $[s_p, e_p]$ on the shared clock (Section~\ref{sec:align-cross}), mixing early-arrival waiting with actual data transfer. Defining the group's \emph{rendezvous time} $\rho_K$ as the latest arrival among participants splits each interval $[s_p, e_p]$ into two phases:
\begin{equation}\label{eq:rendezvous}
\rho_K = \max_{p \in K} s_p, \qquad
w_p = \rho_K - s_p, \qquad
c_p = e_p - \rho_K .
\end{equation}
Here $w_p$ is the \emph{barrier wait} (idle time waiting for slower peers; $w_p = 0$ for the last arriver), and $c_p$ is the \emph{communication body} (actual data-transfer time once all ranks have arrived). All three capabilities in Section~\ref{sec:cap} rely on this split: observation separates exposed transfer time from straggler waiting, diagnosis jumps across the barrier to the last arriver, and simulation propagates one rank's timing shift to the whole group. (For all-to-all collectives, $\rho_K$ is a conservative group-wide bound because each receiver strictly waits only for its own senders; Section~\ref{sec:limitations}.)

Applying Eq.~\eqref{eq:rendezvous} requires knowing how a timed interval maps to underlying communication. Each operation definition declares one of four communication-interval semantics: (1)~rank-local compute with no collective, (2)~a composite interval wrapping an internal collective (such as TP or CP inside attention), (3)~a standalone collective whose exit marks local-rank completion (such as MoE dispatch and combine, split via Eq.~\eqref{eq:rendezvous}), or (4)~a collective whose exit guarantees group-wide completion (details in Appendix~\ref{app:base}). Asynchronous operations whose launch order cannot be proven statically keep their measured durations for summary statistics without receiving inferred dependency edges.

\subsubsection{Structure compilation}\label{sec:graph-compile}

Offline \emph{structure compilation} takes two static inputs: a pipeline specification derived from the training configuration (parallelism degrees, pipeline schedule policy, and layer partitioning) and declarative \emph{operation definitions} giving each operation's presence condition, target stream, pass direction, parallel group scope, and intra-unit dependency template. From these inputs, the compiler builds the all-rank graph in four steps (Appendix~\ref{app:base}). First, it instantiates the ordered scheduling units on each PP stage to form PipelineIR. Second, it lowers each unit into its OperationIR subgraph while recording unit-to-operation ownership explicitly---needed because a fused unit such as F5$\cdot$B2 launches operations carrying B2's microbatch coordinates rather than the unit's own. Third, it chains consecutive units along each stream and attaches step-start and step-end operations. Finally, it wires cross-rank PP transfers by matching producer--consumer coordinates across adjacent stages and groups collective participants by parallel scope.

Rather than materializing a separate graph per rank, the compiler exploits replica symmetry through \emph{pattern reuse}. Because symmetric replicas---such as all DP, CP, and EP ranks in the same PP stage---execute identical per-rank graphs, the compiler stores each unique structure once as a reusable \emph{pattern} and maps ranks to it. In typical production setups, the number of distinct patterns equals the PP degree, keeping graph memory nearly constant as the cluster grows (Section~\ref{sec:eval-cost}).

Fixing expected work and dependencies before binding also turns the compiled graph into a sanity check on both configuration and telemetry. Invalid configurations (such as mismatched layer partitions or duplicate microbatch schedules) fail compilation immediately. During binding, missing, conflicting, or malformed runtime records remain explicitly unresolved rather than being zero-filled or borrowed from other steps; any downstream pass run on an incomplete binding marks its output as partial and lists the exact unresolved nodes and ranks. In return, relying on declarative definitions requires maintaining the framework operation catalog. Mistyped event names or presence conditions surface immediately during binding as systematic unmatched records, leaving silently omitted intra-unit edges as the main residual risk (evaluated in Section~\ref{sec:eval-base}).

\subsection{Semantic alignment}\label{sec:align}

A compiled dependency graph specifies only static execution structure. To analyze runtime behavior, MGraph binds heterogeneous records onto graph nodes without rewriting raw timestamps---for example, joining token counts, operation durations, kernels, and GPU clocks on an expert MLP to distinguish routing skew from thermal throttling. These records span five layers: the three IR levels (Section~\ref{sec:graph-levels}), a \emph{workload layer} above (algorithmic demand), and a \emph{hardware layer} below (device telemetry). Alignment links them along two axes: \emph{cross-rank alignment} relates peer operations across GPUs (Section~\ref{sec:align-cross}), and \emph{cross-level alignment} connects the five layers within each rank (Section~\ref{sec:align-vertical}). Because alignment attaches attributes without altering graph topology, instances from different steps or jobs can be compared node by node.

\subsubsection{Cross-rank alignment}\label{sec:align-cross}

Comparing execution across thousands of GPUs requires placing every rank's records in the same time and coordinate space. Cross-rank alignment establishes two cluster-wide references: a shared clock that puts per-GPU timestamps onto a common timeline, and semantic identities paired with physical coordinates that match equivalent operations across peers and map each rank to its parallel groups and physical host.

\paragraph{Shared clock.}EventTracker records GPU operation timestamps relative to each rank's local step-start event, so raw timestamps cannot be compared across ranks. Following veScale's NDTimeline~\citep{vescale}, MGraph anchors GPU timelines to cluster-synchronized host time by sampling host wall-clock timestamps right after each rank's step-start and step-end GPU device events complete (yielding $h^{\text{start}}_r$ and $h^{\text{end}}_r$, with total GPU step span $t^{\text{end}}_r$). For any event with elapsed GPU time $t^{\text{local}}$ since step start, MGraph maps it onto the shared clock as
\[
t = \underbrace{\left(h^{\text{start}}_r - \min_{r'} h^{\text{start}}_{r'}\right)}_{\text{zero-point shift}} + \underbrace{\kappa_r \cdot t^{\text{local}}}_{\text{rate correction}}, \qquad \kappa_r = \frac{h^{\text{end}}_r - h^{\text{start}}_r}{t^{\text{end}}_r}.
\]
Subtracting $\min_{r'} h^{\text{start}}_{r'}$ aligns all ranks to the earliest rank's step start, while $\kappa_r$ corrects crystal oscillator drift between each GPU and its host. Even though oscillator drift is only a few parts per million, omitting $\kappa_r$ lets cross-rank error grow linearly over steps lasting tens of seconds. Per-step rate correction removes this linear drift and holds collective exit-time spread steady around 0.38\,ms throughout the step (an empirical residual rather than a hard bound; Section~\ref{sec:eval-base}). Cross-rank comparisons apply an explicit tie tolerance (Section~\ref{sec:diag}), and missing or out-of-bounds clock anchors leave the affected rank's records unresolved (Appendix~\ref{app:base}).

\paragraph{Semantic identity and physical coordinates.}Across ranks, equivalent operations match by their \emph{semantic identity}: the logical coordinate tuple (microbatch, model chunk, model layer, operation) encoded in EventTracker's observation key and preserved across graph transformations (Section~\ref{sec:pass}). Collective peers link through their compiled parallel scopes. Alongside logical identity, \emph{physical coordinates} map each rank to its TP, CP, EP, PP, and DP groups as well as its physical host machine, enabling diagnosis to aggregate node-level anomalies into hardware fault domains (Section~\ref{sec:diag}).

\subsubsection{Cross-level alignment}\label{sec:align-vertical}

Within each rank, cross-level alignment connects all five execution layers around OperationIR. Because structure compilation already records which PipelineIR scheduling unit owns each OperationIR node, MGraph attaches the remaining three layers using each data source's most reliable join key: the workload layer by semantic identity, KernelIR by host submission order, and the hardware layer by physical coordinates and time interval.

\paragraph{Workload layer: by semantic identity.}Algorithmic workload counters carry explicit model coordinates and bind directly by (step, rank, microbatch, model chunk, model layer) without relying on timestamps: routed MoE token counts attach to the matching dispatch, expert MLP, and combine nodes. For context-parallel attention, MGraph records actual unmasked causal-attention compute area rather than raw token count, because sequence sharding can equalize token counts across CP ranks while causal masking still leaves actual compute heavily skewed.

\paragraph{KernelIR: by submission order.}Matching GPU kernels to operations by execution-time overlap is fragile: the host enqueues kernels asynchronously, and kernels from different operations routinely run concurrently across compute and communication streams. On the host, however, the training thread submits GPU work in order, so MGraph uses host \emph{submission order} instead. On sampled steps, EventTracker brackets each operation with start and end device events (plus an optional profiler annotation range for cross-checking; Section~\ref{sec:eval-base}). Every runtime API call---both event recordings and kernel launches---receives a monotonically increasing correlation ID. Any device activity whose ID falls between an operation's start and end IDs belongs deterministically to that operation, regardless of its stream or GPU execution time (Appendix~\ref{app:base}). This avoids the multi-stream misattribution of time-overlap matching (Section~\ref{sec:eval-base}) and transitively links device kernels to workload and hardware context. KernelTracker simultaneously captures low-overhead Python call stacks at host kernel launch and uses the same correlation IDs to map successfully correlated CUDA launch calls and GPU kernel execution intervals back to their originating source-code locations (Section~\ref{sec:tracker}).

\paragraph{Hardware layer: by physical coordinates and time interval.}Device telemetry arrives as continuous per-GPU time series without model context. Physical coordinates map each rank to its physical GPU, and MGraph slices the telemetry stream over each operation's shared-clock interval $[s_v, e_v]$, annotating every operation with concurrent hardware state such as core clock frequency (used in Section~\ref{sec:case-power} to trace a deployment gap to power throttling).

\subsection{Measurement and transformation passes}\label{sec:pass}

Combining the compiled dependency graph (Section~\ref{sec:graph}) with its aligned multi-layer bindings (Section~\ref{sec:align}) produces an immutable \emph{execution instance}---a complete snapshot of one sampled step. To keep all downstream analyses consistent, reusable, and safe to compose on the same snapshot, MGraph organizes them into two kinds of compiler-style passes: read-only \emph{measurement passes} and copy-on-write \emph{transformation passes}.

\paragraph{Measurement passes.}A measurement pass inspects an execution instance without modifying it and produces dependency-aware metrics---such as pipeline bubbles, critical paths, per-operation latencies, or communication overlap. Because the underlying instance is immutable, multiple passes can run on the same step without interfering with one another, and every downstream report shares one consistent definition of graph dependencies and wait time.

\paragraph{Transformation passes.}A transformation pass supports what-if analysis by deriving a new execution instance via copy-on-write, leaving the original observation untouched. It proceeds in two stages: first, one or more \emph{graph-editing passes} explicitly modify the graph topology or node durations (e.g., splitting collectives at rendezvous, adjusting durations, or rewiring dependencies) without altering timestamps; second, a dedicated \emph{schedule-replay pass} (Section~\ref{sec:sim}) recomputes all timestamps globally. Throughout editing, unmodified nodes retain their original semantic identities so pre- and post-edit instances remain comparable node by node. Because the output is itself a standard execution instance, it can pass straight back into any measurement pass to evaluate how an optimization shifts critical paths, bubbles, or overlap. Section~\ref{sec:cap} builds observation, diagnosis, and simulation on this shared pass interface.

%% file: sections/capabilities.tex
\section{Observation, diagnosis, and simulation on one timing model}\label{sec:cap}

Section~\ref{sec:base} packages each sampled step into an aligned dependency graph and an immutable execution instance. Next, we define the \emph{dependency timing model}, which expresses end-to-end step duration using graph topology and two quantities per node (Section~\ref{sec:cap-model}). We then build observation, diagnosis, and simulation as three complementary analyses on this model (Sections~\ref{sec:observe}--\ref{sec:sim}). Using Figures~\ref{fig:symptom} and~\ref{fig:1f1b} as running examples, we show how they answer distinct operational questions while sharing one graph, one set of timings, and directly composable outputs.

\subsection{Dependency timing model}\label{sec:cap-model}

For any node $v$ in OperationIR, let $s_v$ and $e_v$ denote its measured start and end timestamps on the shared clock, $d_v = e_v - s_v$ its duration, and $\pred(v)$ its predecessors in the dependency graph. We define $v$'s \emph{dependency-ready time} $r_v$ and \emph{start gap} $g_v$ as
\begin{equation}\label{eq:gap}
r_v = \max_{u \in \pred(v)} e_u, \qquad g_v = s_v - r_v ,
\end{equation}
with $r_v = 0$ when $\pred(v) = \emptyset$. Substituting $d_v = e_v - s_v$ into Eq.~\eqref{eq:gap} (taking the empty maximum at source nodes as $0$) gives a per-node completion recurrence,
\begin{equation}\label{eq:recur}
e_v \;=\; \max_{u \in \pred(v)} e_u \;+\; g_v \;+\; d_v .
\end{equation}
Unrolling Eq.~\eqref{eq:recur} from source nodes to sink nodes expresses overall step completion as the length of the \emph{maximizing chain}---the dependency chain $C$ with the largest total sum:
\begin{equation}\label{eq:step}
T_{\text{end}} \;=\; \max_{\text{dependency chain } C} \;\sum_{v \in C} \left(d_v + g_v\right).
\end{equation}

Eq.~\eqref{eq:step} holds exactly on measured timestamps without parameter fitting. Here $d_v$ is $v$'s execution time once started, while $g_v$ is the extra delay from predecessor completion ($r_v$) to execution start ($s_v$)---typically host-side launch latency or unmodeled synchronization. When $v$ is already queued waiting only for its predecessors, an upstream slowdown shifts $r_v$ and $s_v$ equally, leaving $g_v$ unchanged; thus $g_v$ isolates local delays at $v$ from upstream slowdowns. Small negative values from cross-rank clock residuals are clipped to $g^+_v = \max(0, g_v)$ during replay (Section~\ref{sec:sim}).

Collective rendezvous constraints (Eq.~\eqref{eq:rendezvous}) fit into the same DAG recurrence by splitting each participant $p \in K$ into an \emph{arrival (barrier) node} $a_p$ (inheriting $p$'s incoming edges) and a \emph{communication body node} $b_p$ (inheriting $p$'s outgoing edges and depending on every $a_q$ in $K$):
\[
\begin{aligned}
a_p:\quad & \pred(a_p) = \pred(p), && g_{a_p} = g_p, && d_{a_p} = 0 &&\Longrightarrow\quad r_{a_p} = r_p,\;\; s_{a_p} = e_{a_p} = s_p, \\
b_p:\quad & \pred(b_p) = \{a_q : q \in K\}, && g_{b_p} = 0, && d_{b_p} = c_p &&\Longrightarrow\quad r_{b_p} = s_{b_p} = \rho_K,\;\; e_{b_p} = e_p.
\end{aligned}
\]
Each rank's barrier wait $w_p = \rho_K - s_p$ emerges naturally from the slowest peer rather than as a fixed duration. MGraph materializes this split on demand for standalone collectives (Appendix~\ref{app:base}).

Under Eq.~\eqref{eq:step}, all three capabilities operate on the same $(d_v, g_v)$ state:
\begin{itemize}
\item \emph{Observation (time accounting)} breaks down a measured step across pipeline phases, critical operations, and exposed communication, comparing nodes against the global distribution of same-kind operations to find optimization headroom.
\item \emph{Diagnosis (root-cause localization)} traces a slowed step backward along its maximizing chains and compares each suspect node's $d_v$ and $g_v$ against peer ranks executing the exact same operation, isolating which machine slowed down on its own.
\item \emph{Simulation (what-if replay)} modifies selected node durations or dependencies while keeping measured $(d_v, g^+_v)$ on all other nodes, recomputing timestamps to estimate end-to-end speedup before changing code.
\end{itemize}
All three capabilities read and write the same execution-instance format, so outputs pass directly from one to the next without translation. Bottlenecks from observation or root-cause graph nodes from diagnosis specify which nodes to edit in simulation, and any replayed instance feeds straight back into observation to show where bottlenecks move.

\subsection{Observation}\label{sec:observe}

Observation answers where step time goes and where real optimization headroom lies. Simple per-rank summaries are easily misleading: they mix collective barrier waiting with network transfer, and they treat off-critical-path slowdowns as step-level savings. MGraph avoids both pitfalls with read-only measurement passes over the dependency graph (Section~\ref{sec:pass}). Five passes narrow down bottlenecks progressively: (1)~pipeline bubbles on PipelineIR, (2)~critical-path operations and outliers on OperationIR, (3)~exposed communication across concurrent streams, (4)~workload imbalance versus slow execution, and (5)~host-submission stalls on KernelIR.

\paragraph{Pipeline bubble decomposition.}On PipelineIR, a bubble is time during which a rank executes no scheduling unit. MGraph breaks down pipeline bubbles along two axes (Algorithm~\ref{alg:bubble}, Appendix~\ref{app:observe}). By \emph{phase}, warm-up, steady state, and cool-down each contribute their phase span minus the active duration of their units, summing to rank $r$'s total bubble $B_r$. Here the warm-up span starts at the global pipeline release $t_{\text{start}}$, defined as the latest rather than earliest first-stage warm-up start so step-entry launch skew across first-stage replicas is not counted as pipeline idle time. By \emph{cause}, three terms partition the cluster-mean bubble:
\begin{itemize}
\item \emph{Theoretical bubble} ($B_{\text{theo}}$): the fill-and-drain idle time unavoidable even under ideal balance, equal to $\mathrm{PP}-1$ steady-state unit durations ($\mathrm{PP}$ is the pipeline-parallel degree). Lowering $B_{\text{theo}}$ requires changing the pipeline schedule, PP degree, virtual pipeline degree, or microbatch count.
\item \emph{Imbalance bubble} ($B_{\text{imb}}$): extra waiting caused by uneven execution times across two dimensions. Across PP stages, faster stages stall on the slowest stage; MGraph measures this using the mean steady-state bubble of interior stages ($0 < \pi_r < \mathrm{PP}-1$), excluding boundary stages that wait in only one direction (Algorithm~\ref{alg:bubble}). Across \emph{model groups} (complete model replicas), it adds the tail time faster replicas wait for the slowest replica. Both terms point to uneven layer partitioning or workload skew.
\item \emph{Architectural residual} ($B_{\text{arch}}$): the remaining bubble $\frac{1}{|\mathcal{P}|}\sum_{r \in \mathcal{P}} B_r - B_{\text{theo}} - B_{\text{imb}}$ not captured by the two estimates above---for example, differences between warm-up/cool-down and steady-state execution (such as compute--communication overlap active only in steady state under combined 1F1B) as well as estimation residuals (Appendix~\ref{app:observe}).
\end{itemize}

\begin{algorithm}[tbp]
\caption{Pipeline bubble decomposition}\label{alg:bubble}
\begin{algorithmic}[1]
\Require Set of ranks $\mathcal{P}$; set of model groups $\mathcal{M}$, with $m_r \in \mathcal{M}$ the group of rank $r$; PP stage $\pi_r \in \{0,\dots,\mathrm{PP}-1\}$ of each rank; for each rank, its PipelineIR scheduling units, each tagged warm-up, steady, or cool-down, with measured intervals on the shared clock
\Ensure Per-rank phase bubbles $B^{\text{warm}}_r, B^{\text{steady}}_r, B^{\text{cool}}_r$ (scalars); mean bubbles by cause $B_{\text{theo}}, B_{\text{imb}}, B_{\text{arch}}$ (scalars)
\AlgPhase{Step 1: global reference times}
\State $t_{\text{start}} \gets \max\{\text{start of the first warm-up unit of } r : r \in \mathcal{P},\ \pi_r = 0\}$ \Comment{pipeline release}
\State $t_{\text{end}}(m) \gets \max\{\text{end of the last unit of } r : r \in \mathcal{P},\ m_r = m\}$ for each $m \in \mathcal{M}$
\State $t_{\text{end}} \gets \max_{m \in \mathcal{M}} t_{\text{end}}(m)$ \Comment{end of the whole LLM pipeline}
\AlgPhase{Step 2: bubbles by phase, per rank}
\ForAll{$r \in \mathcal{P}$}
  \State $s^{\text{steady}}_r \gets$ start of the first steady unit of $r$;\quad $e^{\text{steady}}_r \gets$ end of the last steady unit of $r$
  \State $d^{\text{phase}}_r \gets$ sum of measured durations of $r$'s units for each $\text{phase} \in \{\text{warm}, \text{steady}, \text{cool}\}$
  \State $n^{\text{steady}}_r \gets$ number of steady units of $r$
  \State $B^{\text{warm}}_r \gets \max(0,\ s^{\text{steady}}_r - t_{\text{start}} - d^{\text{warm}}_r)$ \Comment{span minus busy time}
  \State $B^{\text{steady}}_r \gets \max(0,\ e^{\text{steady}}_r - s^{\text{steady}}_r - d^{\text{steady}}_r)$
  \State $B^{\text{cool}}_r \gets \max(0,\ t_{\text{end}} - e^{\text{steady}}_r - d^{\text{cool}}_r)$
  \State $B_r \gets B^{\text{warm}}_r + B^{\text{steady}}_r + B^{\text{cool}}_r$ \Comment{total bubble of $r$}
\EndFor
\AlgPhase{Step 3: bubbles by cause, averaged over $\mathcal{P}$}
\State $\bar d^{\text{unit}}_r \gets d^{\text{steady}}_r / n^{\text{steady}}_r$ for each $r \in \mathcal{P}$ \Comment{measured mean steady unit}
\State $B_{\text{theo}} \gets (\mathrm{PP}-1)\cdot \frac{1}{|\mathcal{P}|}\sum_{r \in \mathcal{P}} \bar d^{\text{unit}}_r$ \Comment{fill and drain cross $\mathrm{PP}-1$ boundaries}
\State $w_{\text{mid}} \gets \mathrm{PP}/(\mathrm{PP}-2)$ if $\mathrm{PP} > 2$, else $0$ \Comment{makes the mean over $\mathcal{P}$ the middle-stage mean}
\ForAll{$r \in \mathcal{P}$}
  \State $B^{\text{stage}}_r \gets w_{\text{mid}} \cdot B^{\text{steady}}_r$ if $0 < \pi_r < \mathrm{PP}-1$, else $0$ \Comment{imbalance across stages}
  \State $B^{\text{group}}_r \gets t_{\text{end}} - t_{\text{end}}(m_r)$ \Comment{waiting for the slowest model group}
\EndFor
\State $B_{\text{imb}} \gets \frac{1}{|\mathcal{P}|}\sum_{r \in \mathcal{P}} \big(B^{\text{stage}}_r + B^{\text{group}}_r\big)$
\State $B_{\text{arch}} \gets \frac{1}{|\mathcal{P}|}\sum_{r \in \mathcal{P}} B_r - B_{\text{theo}} - B_{\text{imb}}$ \Comment{residual; may be negative}
\State \Return $\{(B^{\text{warm}}_r, B^{\text{steady}}_r, B^{\text{cool}}_r)\}_{r \in \mathcal{P}}$, $B_{\text{theo}}$, $B_{\text{imb}}$, $B_{\text{arch}}$
\end{algorithmic}
\end{algorithm}

\paragraph{Critical path and outlier impact.}Bubble decomposition captures idle gaps between scheduling units; locating bottlenecks inside active work requires moving to OperationIR. Here MGraph computes the \emph{critical path} $P$---the longest chain weighted by node durations $d_v$---in one topological pass (Algorithm~\ref{alg:cp}, Step~1). Unlike the full maximizing chain $C$ (Eq.~\eqref{eq:step}), $P$ follows only explicit intra-rank and PP-transfer edges, omitting start gaps $g_v$ and cross-rank collective jumps. This separates per-pipeline operation time ($|P|$) from launch gaps and cross-replica skew ($T_{\text{end}} - |P|$) and enables parallel per-PP-group computation (Section~\ref{sec:engineering}). Any barrier waits embedded in raw $d_v$ are separated next by Eq.~\eqref{eq:overlap}. Along $P$, each kind's duration share $\phi_k$ highlights primary targets, while off-path nodes carry positive \emph{slack}. To estimate tail-latency headroom (Step~2), MGraph flags outliers above Tukey's upper fence ($Q_3 + 1.5\,\text{IQR}$) per kind $k$ across the whole graph and computes the non-outlier mean $\bar d_k$. Replacing on-path outliers with $\bar d_k$ and summing the reductions with $P$ fixed yields $\Omega_P$ (under-sampled kinds stay unevaluated rather than zero). Because fixing $P$ ignores alternative paths and schedule shifts, $\Omega_P$ serves as a fast screening bound while gap-preserving replay (Section~\ref{sec:sim}) estimates actual gains. Together, $P$ and $\Omega_P$ adapt classical critical-path and wait-state analysis~\citep{criticalpath,scalasca} to framework-compiled graphs.

\begin{algorithm}[tbp]
\caption{Critical path and outlier impact}\label{alg:cp}
\begin{algorithmic}[1]
\Require Execution instance $X$: node set $\mathcal{V}$, predecessor sets $\pred(v) \subseteq \mathcal{V}$ (explicit intra-rank and PP-transfer edges), duration $d_v$ of each node; operation kind $k(v)$ of each node, with $\mathcal{K}$ the set of kinds
\Ensure Critical path $P$ (sequence of nodes) and its length $|P|$; share $\phi_k$ of each kind on $P$ (scalar per kind); outlier impact $\Omega_P$ (scalar)
\AlgPhase{Step 1: duration-weighted longest path}
\ForAll{$v \in \mathcal{V}$, in topological order} \Comment{$D_v$: length of the longest chain ending at $v$}
  \If{$\pred(v) = \emptyset$} \ $D_v \gets d_v$;\ \ $\text{prev}_v \gets \text{none}$ \Comment{source node: no predecessor}
  \Else \ $\text{prev}_v \gets \arg\max_{u \in \pred(v)} D_u$;\ \ $D_v \gets D_{\text{prev}_v} + d_v$
  \EndIf
\EndFor
\State $v_{\text{last}} \gets \arg\max_{v \in \mathcal{V}} D_v$;\quad $|P| \gets D_{v_{\text{last}}}$
\State $P \gets (v_1, \dots, v_n)$ obtained by following $\text{prev}$ back from $v_{\text{last}}$ until $\text{prev} = \text{none}$
\State $\phi_k \gets \frac{1}{|P|}\sum_{v \in P,\ k(v)=k} d_v$ for each $k \in \mathcal{K}$ \Comment{shares sum to 1}
\AlgPhase{Step 2: outlier impact on the path}
\ForAll{$k \in \mathcal{K}$} \Comment{statistics over all nodes of kind $k$, on or off $P$}
  \State $\mathcal{D}_k \gets \{d_v : v \in \mathcal{V},\ k(v)=k\}$ \Comment{multiset of durations}
  \State $d^{\text{fence}}_k \gets Q_3(\mathcal{D}_k) + 1.5\,\big(Q_3(\mathcal{D}_k) - Q_1(\mathcal{D}_k)\big)$ \Comment{Tukey upper fence; $Q_1, Q_3$: quartiles}
  \State $\bar d_k \gets \operatorname{mean}\{x \in \mathcal{D}_k : x \le d^{\text{fence}}_k\}$ \Comment{mean of non-outliers}
\EndFor
\State $\Omega_P \gets \sum_{v \in P,\ d_v > d^{\text{fence}}_{k(v)}} \big(d_v - \bar d_{k(v)}\big)$ \Comment{path shortening if on-path outliers shrink to $\bar d_k$}
\State \Return $P$, $|P|$, $\{\phi_k\}_{k \in \mathcal{K}}$, $\Omega_P$
\end{algorithmic}
\end{algorithm}

\paragraph{Communication--computation overlap.}When critical-path attribution highlights collective communication (such as MoE dispatch or combine under combined 1F1B), engineers must tell whether time is lost to waiting for slower peers or to unhidden data transfer. Because local compute cannot hide barrier wait $w_p$, MGraph evaluates overlap strictly on the \emph{communication body} $[\rho_K, e_p]$ of duration $c_p = e_p - \rho_K$ (Section~\ref{sec:graph-edges}). For a single collective call $K$ and each participant $p \in K$, let $\mathcal{I}^{\text{comp}}_p = \bigcup_{u \in \mathcal{V}^{\text{comp}}_p} [s_u, e_u]$ be the union of compute-stream intervals on $p$'s rank (merging nested or adjacent ops to avoid double-counting), and let $\operatorname{len}(\cdot)$ denote total length. The \emph{covered} and \emph{exposed} portions of $p$'s communication body are
\begin{equation}\label{eq:overlap}
c^{\text{cov}}_p = \operatorname{len}\!\big([\rho_K, e_p] \cap \mathcal{I}^{\text{comp}}_p\big), \qquad
c^{\text{exp}}_p = c_p - c^{\text{cov}}_p .
\end{equation}
Within a step, each collective kind executes repeatedly across layers, microbatches, and rank groups of its communication domain (e.g., per-stage EP groups). Grouping all participant nodes from these calls $K$ by collective kind and owning pipeline phase (warm-up, steady state, or cool-down) forms a participant sample set $\mathcal{S}$ across measured ranks $\mathcal{P}_{\mathcal{S}}$, from which MGraph computes the \emph{overlap coverage} ratio and \emph{per-rank exposed time}:
\[
\mathrm{Cov}(\mathcal{S}) = \frac{\sum_{p \in \mathcal{S}} c^{\text{cov}}_p}{\sum_{p \in \mathcal{S}} c_p}, \qquad
E_{\text{rank}}(\mathcal{S}) = \frac{1}{|\mathcal{P}_{\mathcal{S}}|} \sum_{p \in \mathcal{S}} c^{\text{exp}}_p ,
\]
where $E_{\text{rank}}(\mathcal{S})$ is directly comparable to step time. Together with $w_p$, these metrics guide the fix: low $\mathrm{Cov}(\mathcal{S})$ with short barrier waits means transfer itself outlasts concurrent compute, calling for communication tuning or better overlap (Section~\ref{sec:case-expose}), whereas high $\mathrm{Cov}(\mathcal{S})$ with long barrier waits points to upstream peer imbalance.

\paragraph{Correlating load and duration.}When critical-path share or barrier waits point to slow computation, MGraph uses the aligned workload layer to tell heavier algorithmic load apart from slower execution. It tracks MoE token balance (within and across hosts in each EP group) and causal-attention compute under CP~\citep{bytescale,megascalemoe,deepseekv3}. For expert MLPs, it further fits a linear model $\hat d(n) = \alpha n + \beta$ across all instances relating duration to routed token count $n$ (Figure~\ref{fig:moe-fit}), where $\alpha$ is per-token cost and $\beta$ is fixed overhead. Slow operations \emph{on} this line ran at normal speed under heavier load and call for load rebalancing; operations well \emph{above} it ran slower than their load predicts, flagging candidates for KernelIR and GPU-clock inspection---a signal that uncovered both runtime kernel recompilation (Section~\ref{sec:case-other}) and power throttling (Section~\ref{sec:case-power}).

\paragraph{Host-submission stalls.}Step time can also be CPU-bound due to Python dispatch overhead, small fragmented kernels, or implicit synchronizations. Even when all ranks are affected equally, these delays inflate operation start gaps $g_v$ and leave GPU idle gaps inside operations. Using KernelTracker traces routinely sampled on selected head and tail ranks (Section~\ref{sec:tracker}), MGraph compares each kernel's host launch time against the finish time of its intra- and cross-stream device predecessors. Any gap where the GPU waits for the host to submit a ready kernel is marked as \emph{host-submission idle} (Appendix~\ref{app:engineering}). Pairing these intervals with launch-time call stacks quantifies CPU-bound idle time and points directly to the responsible modules and source lines.

\subsection{Diagnosis}\label{sec:diag}

While observation summarizes where step time goes across operation classes, an asymmetric straggler or fail-slow fault makes hundreds of waiting peers look equally slow; diagnosis identifies which rank actually slowed down on its own and which physical machine hosts it. By combining dependency structure (who waits for whom) with parallel symmetry (which operations do equivalent work)~\citep{holmes,greyhound,stragglers,c4,ccld}, it separates local delays from waits propagated across collectives and PP transfers. Under Eq.~\eqref{eq:step}, a node on a maximizing chain finishes late either because its own $d_v$ or $g_v$ grew (local root cause) or because upstream delays shifted its ready time $r_v$ (propagation). Unlike observation, which pools all operations of a kind, diagnosis compares each suspect node only against peers sharing the exact same semantic identity. To scale to tens of millions of nodes, it walks unsplit OperationIR nodes directly and binds timing on demand for backtracked nodes and their peers (Section~\ref{sec:engineering}). Algorithm~\ref{alg:diag} implements this in four steps (Figure~\ref{fig:diag}).

\fig[!htb]{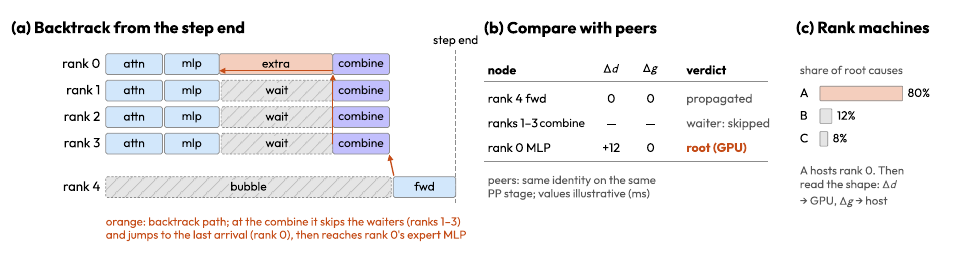}{Diagnosis on the frequency-throttling scenario of Figure~\ref{fig:symptom} (illustrative values). (a)~Backtracking skips waiting peers at the combine barrier and jumps to rank~0, the latest entrant; (b)~comparison against the peer reference isolates local excesses; (c)~root causes aggregate onto a single machine, where the evidence profile identifies the fault class.}

\begin{algorithm}[!t]
\caption{Root-cause diagnosis}\label{alg:diag}
\begin{algorithmic}[1]
\Require Execution instance $X$: unsplit OperationIR node set $\mathcal{V}$, $\pred(v)$, and for each node its measured start $s_v$, end $e_v$, duration $d_v$, dependency-ready time $r_v$, and start gap $g_v$ (Eq.~\eqref{eq:gap}); tie tolerance $\tau$ (default 0.1\,ms); anomaly threshold $\theta$ (default 2\,ms)
\Ensure Blocking subgraph $\mathcal{B}$, anomalous graph nodes $\mathcal{A}$, root-cause graph nodes $\mathcal{R}$ (sets, $\mathcal{R} \subseteq \mathcal{A} \subseteq \mathcal{B} \subseteq \mathcal{V}$); machines ranked by root-cause count
\AlgPhase{Step 1: backtrack the blocking subgraph}
\State $\mathcal{V}_{\text{end}} \gets \{v \in \mathcal{V} : v \text{ has no successor}\}$;\quad $T_{\text{end}} \gets \max_{v \in \mathcal{V}_{\text{end}}} e_v$
\State $\mathcal{B} \gets \emptyset$;\quad $\mathcal{E} \gets \emptyset$;\quad $\mathcal{Q} \gets \bigcup_{v \in \mathcal{V}_{\text{end}} : T_{\text{end}} - e_v \le \tau} \Call{Entry}{v}$ \Comment{$\mathcal{Q}$: frontier; $\mathcal{E}$: latest entrants}
\While{$\mathcal{Q} \setminus \mathcal{B} \neq \emptyset$}
  \State take any $v \in \mathcal{Q} \setminus \mathcal{B}$;\quad $\mathcal{B} \gets \mathcal{B} \cup \{v\}$
  \ForAll{$u \in \pred(v)$ with $r_v - e_u \le \tau$} \Comment{predecessors that set $r_v$, within $\tau$}
    \State $\mathcal{Q} \gets \mathcal{Q} \cup \Call{Entry}{u}$
  \EndFor
\EndWhile
\AlgPhase{Step 2: compare against the peer reference}
\ForAll{$v \in \mathcal{B}$}
  \State $\mathcal{N}(v) \gets \{w \in \mathcal{V} : w \text{ has $v$'s semantic identity and PP stage, with valid timing}\}$ \Comment{peer set; $v \in \mathcal{N}(v)$}
  \State $\bar d^{\text{peer}}_v \gets \operatorname{mean}_{w \in \mathcal{N}(v)} d_w$;\quad $\bar g^{\text{peer}}_v \gets \operatorname{mean}_{w \in \mathcal{N}(v)} g_w$
  \State $\Delta d_v \gets d_v - \bar d^{\text{peer}}_v$;\quad $\Delta g_v \gets g_v - \bar g^{\text{peer}}_v$ \Comment{duration and gap excess; may be negative}
  \State $\ell_v \gets \Delta d_v + \Delta g_v$ \Comment{local delay introduced by $v$ itself}
\EndFor
\State $\mathcal{A} \gets \{v \in \mathcal{B} : \ell_v > \theta\}$ \Comment{anomalous nodes}
\AlgPhase{Step 3: determine root causes}
\ForAll{$v \in \mathcal{A}$} \Comment{$\mathrm{ev}_v$: root evidence}
  \If{$v$ carries no communication semantics} \ $\mathrm{ev}_v \gets \max(\Delta d_v, \Delta g_v)$
  \ElsIf{$v \in \mathcal{E}$} \ $\mathrm{ev}_v \gets \Delta g_v$ \Comment{a late entrant: only its start gap counts}
  \Else \ $\mathrm{ev}_v \gets 0$ \Comment{waiting peer or even arrival}
  \EndIf
\EndFor
\State $\mathcal{R} \gets \{v \in \mathcal{A} : \mathrm{ev}_v > \theta\}$
\AlgPhase{Step 4: locate the machine}
\ForAll{machine $h$} \Comment{via physical coordinates}
  \State $n^{\mathcal{R}}_h \gets |\{v \in \mathcal{R} : v \text{ runs on } h\}|$;\quad $n^{\mathcal{A}}_h \gets |\{v \in \mathcal{A} : v \text{ runs on } h\}|$
\EndFor
\State sort machines by $n^{\mathcal{R}}_h$ descending, ties broken by $n^{\mathcal{A}}_h$
\State \Return $\mathcal{B}$, $\mathcal{A}$, $\mathcal{R}$, sorted machines
\AlgSep
\Function{Entry}{$u$} \Comment{returns a set of nodes; at a communication node, jumps to latest entrants}
  \If{$u$ carries no communication semantics} \Return $\{u\}$ \EndIf
  \State $K \gets$ nodes of the communication group containing $u$, one per participating rank
  \State $\rho_K \gets \max_{p \in K} s_p$;\quad $K_{\text{late}} \gets \{p \in K : \rho_K - s_p \le \tau\}$ \Comment{Eq.~\eqref{eq:rendezvous}; entered last, within $\tau$}
  \If{$K_{\text{late}} = K$} \Return $\{u\}$ \Comment{no participant was late; stay on $u$'s rank}
  \EndIf
  \State $\mathcal{E} \gets \mathcal{E} \cup K_{\text{late}}$;\quad \Return $K_{\text{late}}$
\EndFunction
\end{algorithmic}
\end{algorithm}

\paragraph{Step 1: backtrack the blocking subgraph.}From the latest-finishing sink nodes, MGraph follows only tight predecessors whose finish times set $r_v = \max_{u \in \pred(v)} e_u$ (Eq.~\eqref{eq:recur}) within a \emph{tie tolerance} $\tau$ that absorbs small clock residuals. The visited nodes form the \emph{blocking subgraph} $\mathcal{B}$ across streams, PP transfers, and collectives. A node \emph{carries communication semantics} if it belongs to Categories~(2)--(4) of Section~\ref{sec:graph-edges}---either a standalone collective (such as MoE dispatch/combine or synchronous gradient reduction) or a composite operation wrapping internal collectives (attention when $\mathrm{TP} > 1$ or $\mathrm{CP} > 1$, and expert MLP under expert tensor parallelism, $\mathrm{ETP} > 1$). On such nodes, a late-finishing rank was typically waiting at the barrier. \textsc{Entry} therefore compares outer start timestamps $s_p$ (Appendix~\ref{app:base}) to jump to the latest-arriving peers $K_{\text{late}}$ and records them in $\mathcal{E}$. If all peers arrived within $\tau$ ($K_{\text{late}} = K$), no single peer was late, so backtracking stays on the current rank instead of fanning out.

\paragraph{Step 2: compare against the peer reference.}Within each PP stage, nodes sharing (microbatch, model chunk, model layer, operation) perform symmetric work and form $v$'s peer set $\mathcal{N}(v)$. Their in-step means $(\bar d^{\text{peer}}_v, \bar g^{\text{peer}}_v)$ serve as a self-inclusive \emph{peer reference} (Appendix~\ref{app:diag}), needing no historical healthy baseline (though one can be supplied). Subtracting this reference yields signed excesses $\Delta d_v$ and $\Delta g_v$. Their sum $\ell_v = \Delta d_v + \Delta g_v$ isolates the \emph{local delay} introduced at $v$, since upstream delays shift $r_v$ and $s_v$ equally and cancel out of $g_v = s_v - r_v$. Nodes with $\ell_v > \theta$ enter the anomalous set $\mathcal{A}$. Because the reference is not workload-normalized, heavy routing load can also raise $\Delta d_v$, which Step~4 checks explicitly (Section~\ref{sec:limitations}).

\paragraph{Step 3: isolate root-cause graph nodes.}Being in $\mathcal{A}$ ($\Delta d_v + \Delta g_v > \theta$) does not yet confirm a local root cause: two sub-threshold fluctuations can sum above $\theta$, and a communication node's duration often grows simply from waiting on peers. Step~3 therefore computes a \emph{root evidence} score $\mathrm{ev}_v$ for each $v \in \mathcal{A}$ and admits $v$ to the root-cause set $\mathcal{R}$ only if $\mathrm{ev}_v > \theta$. For a non-communication node, $\mathrm{ev}_v = \max(\Delta d_v, \Delta g_v)$, requiring either duration or start gap alone to exceed $\theta$. For a communication node, $\Delta d_v$ is ignored because it mixes barrier waiting with peer coupling. Instead, a communication node is blamed only if it entered the collective last ($v \in \mathcal{E}$) and launched late on its own ($\mathrm{ev}_v = \Delta g_v > \theta$). If an upstream op slowed its arrival, $\Delta g_v$ stays small and blame passes upstream; if host stalls delayed launching the collective, $\Delta g_v$ spikes even when $d_v$ is shorter than waiting peers' (Fault~B). All other communication nodes ($v \notin \mathcal{E}$)---both waiting peers and evenly arriving groups ($K_{\text{late}} = K$, e.g., under network congestion)---get $\mathrm{ev}_v = 0$, avoiding false single-rank blame. Summing $\ell_v$ over $v \in \mathcal{R}$ gives the \emph{root-cause delay} reported in Section~\ref{sec:eval-diag}.

\paragraph{Step 4: localize the machine and classify the fault.}Physical coordinates map $\mathcal{R}$ and $\mathcal{A}$ to hosts, ranked by root-cause count with anomaly count breaking ties. The top host pinpoints \emph{where} delay enters the graph, and pairing it with observation metrics determines \emph{why} through three checks. First, \emph{workload skew}: root-cause graph nodes with heavier token load or attention area sitting on the load--duration line indicate routing imbalance rather than hardware degradation. Second, \emph{duration vs.\ start gap}: $\Delta d_v$-dominated delay points to slow GPU execution, whereas $\Delta g_v$-dominated delay points to late host-side dispatch despite ready prerequisites. Third, \emph{single-GPU vs.\ whole-machine scope}: root causes on one rank point to a single GPU or worker, whereas root causes across all ranks on the host point to a shared resource (CPU, memory, power, or cooling).

Table~\ref{tab:fault} summarizes the resulting $2 \times 2$ fault taxonomy once workload skew is ruled out. In Figure~\ref{fig:symptom}, backtracking skips the waiting combines on ranks 1--3 and lands on rank~0's expert MLP ($\Delta d_v \approx 12$\,ms under normal load). This places the incident in the upper-left cell (single-GPU compute degradation) and rules out the stretched combines and downstream bubbles as propagated symptoms. When root causes fall into host-side stalls (bottom row of Table~\ref{tab:fault}), signal-triggered full-rank KernelTracker collection allows diagnosis to apply Section~\ref{sec:observe}'s host-submission stall analysis to help locate the stalling modules and code.

\begin{table}[!htb]
\centering\small
\caption{Fault taxonomy derived from root-cause evidence once workload skew is ruled out (Faults~A and~B in Section~\ref{sec:eval-diag} validate the upper-left and lower-right cells, respectively)}
\label{tab:fault}
\begin{tabularx}{\linewidth}{l>{\raggedright\arraybackslash}X>{\raggedright\arraybackslash}X}
\toprule
& \textbf{Single GPU on the host} & \textbf{All ranks on the host} \\
\midrule
\textbf{Dominated by duration excess ($\Delta d_v$)} & Single-GPU degradation, e.g., GPU clock throttling (Fault~A) & Shared GPU-side resource, e.g., chassis power cap or cooling \\
\textbf{Dominated by start-gap excess ($\Delta g_v$)} & Single-process host stall, e.g., worker thread contention & Shared host-side bottleneck, e.g., CPU interrupt storm (Fault~B) \\
\bottomrule
\end{tabularx}
\end{table}

\subsection{Simulation}\label{sec:sim}

Once observation flags a bottleneck or diagnosis isolates a degraded machine, engineers need to know whether an optimization or repair will actually save step time before changing code or draining machines. Simulation answers this what-if question by solving the forward problem on Eq.~\eqref{eq:step}, propagating local duration or topology edits through downstream dependencies much like causal profiling~\citep{coz}. Unlike purely analytical simulators~\citep{calculon,vtrain,simai} that estimate every operator from formulas---allowing modeling errors to compound across deep pipelines---MGraph modifies a measured execution instance directly. Only edited nodes receive new durations, while unchanged nodes keep their measured $d_v$ and $g_v$. Rather than predicting untested configurations from scratch, this yields high-fidelity estimates around a running job. By default, simulation replays the steady-state scheduling units of one EP group (expanding to include active collectives when needed), merges replayed barrier waits back into their parent collectives, and tracks the \emph{steady-state critical path} $L$---the duration-weighted longest path $|P|$ (Algorithm~\ref{alg:cp}) on the replayed steady-state subgraph, where collective durations reflect updated rendezvous waits (Section~\ref{sec:eval-sim}).

\paragraph{Gap-preserving replay.}Function \textsc{Replay} (Algorithm~\ref{alg:sim}) evaluates Eq.~\eqref{eq:recur} in topological order over the split collective graph of Section~\ref{sec:cap-model}, with starred variables denoting replayed timestamps:
\begin{equation}\label{eq:replay}
e^*_v \;=\; \max_{u \in \pred(v)} e^*_u \;+\; g^+_v \;+\; d^*_v .
\end{equation}
Here $g^+_v = \max(0, g_v)$ is fixed once from the original predecessors (clipping tiny negative clock residuals), while $d^*_v$ stays at the measured $d_v$ unless changed by a transformation pass. Because Section~\ref{sec:cap-model} splits each collective into arrival and body nodes, Eq.~\eqref{eq:replay} naturally waits for the slowest peer before starting any communication body, updating barrier waits $w^*_p = \rho^*_K - s^*_{a_p}$ as upstream timings change; synthetic nodes from other graph splits inherit gaps deterministically, and merging each $(a_p, b_p)$ pair back into $[s^*_{a_p}, e^*_{b_p}]$ after replay restores the unsplit graph schema (Appendix~\ref{app:sim}). Consequently, shortening a critical-path op or removing a blocking dependency pulls downstream collectives and successors earlier while preserving their measured launch spacing $g^+_v$, whereas speeding up an off-critical-path op is absorbed by its subsequent barrier wait (Figure~\ref{fig:replay}). Before testing any edit, MGraph replays the unmodified instance $X$ and aborts if step end time deviates by more than 0.1\% (exact when $g_v \ge 0$ and predecessors are observed). Edited replays assume unchanged nodes retain their measured $(d_v, g^+_v)$ after the schedule shifts. This assumption can break if (1)~an edit saturates host-side kernel launch, making fixed $g^+_v$ optimistic, or (2)~a measured $g^+_v$ absorbs an unmodeled synchronization whose release shifts with its signal node, in which case users can substitute an explicit release constraint (Appendix~\ref{app:sim}).

\fig[!htb]{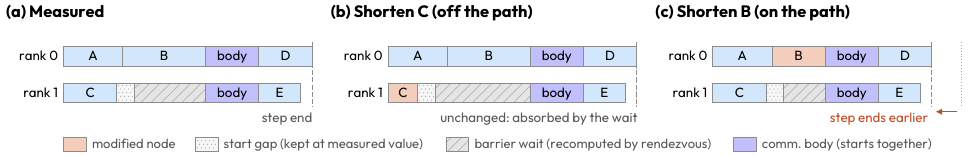}{Gap-preserving replay across collective barriers. (a)~Measured execution; (b)~shortening off-critical-path operation~C merely lengthens its subsequent barrier wait; (c)~shortening critical-path operation~B pulls the collective rendezvous and downstream work earlier.}

\paragraph{Symmetric experiment.}Modeling a candidate optimization $\Phi_T$ (such as advancing part of attention backward) often requires a preparatory \emph{shared transformation} $\Phi_S$ (such as splitting each attention-backward node into two sequential sub-nodes by a duration ratio). Physically, $\Phi_S$ changes neither execution order nor step time. Inside the simulator, however, rewriting nodes and clipping negative clock residuals ($g^+_v$) at new boundaries shifts replayed times by a small bias $\varepsilon_S$ (e.g., $+0.25\%$ in Section~\ref{sec:eval-sim}). Comparing the replayed candidate directly against raw $X$ under metric $M(\cdot)$ (step end time or steady-state critical path $L$) would mix $\varepsilon_S$ into the estimated gain of $\Phi_T$. MGraph cancels this bias via an A/B-style \emph{symmetric experiment}: both Baseline ($X_B$) and Candidate ($X_C$) fork from $\Phi_S(X)$ and differ only in $\Phi_T$ (Figure~\ref{fig:symexp}, Algorithm~\ref{alg:sim}):
\begin{equation}\label{eq:symexp}
X_B = \textsc{Replay}\big(\Phi_S(X)\big), \qquad
X_C = \textsc{Replay}\big(\Phi_T(\Phi_S(X))\big), \qquad
\delta = \frac{M(X_B) - M(X_C)}{M(X_B)} .
\end{equation}
Here positive $\delta$ denotes a relative time reduction (speedup). Because both branches share $\varepsilon_S$, this replay bias cancels to first order. Eq.~\eqref{eq:symexp} reduces to direct comparison when $\Phi_S$ is the identity, while avoiding false positives or hidden gains when $\Phi_T$'s true effect is comparable to $\varepsilon_S$ (Section~\ref{sec:eval-sim}).

\fig[!t]{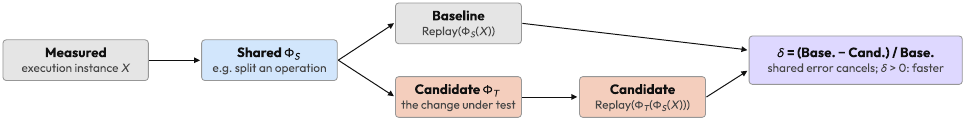}{Symmetric experiment design. Baseline and Candidate fork from the same measured execution instance $X$ after applying the shared preparatory transformation $\Phi_S$, differing solely in the candidate optimization $\Phi_T$.}

\paragraph{Modeling candidate changes.}Transformation passes edit node durations $d^*_v$ or dependency edges to model a wide range of engineering changes. Common patterns include:
(1)~\emph{Operator speedups}, which scale target durations $d^*_v$ proportionally (e.g., evaluating a 20\% faster attention backward);
(2)~\emph{Workload balancing and fault repair}, which reassign durations from a load-to-duration model (e.g., the linear fit $\hat d(n) = \alpha n + \beta$ from Section~\ref{sec:observe} for expert MLPs) or from healthy peer timings---whenever duration scales linearly with load, ideal equalization across a parallel group (mean load $\bar n$) yields the group's mean duration, so MGraph substitutes the empirical group mean directly without adding regression noise (Section~\ref{sec:case-power}); and
(3)~\emph{Schedule and overlap edits}, which split nodes via $\Phi_S$ and rewire dependencies in $\Phi_T$ to reorder execution (e.g., advancing gradient-independent work to hide exposed communication, Section~\ref{sec:case-expose}).
Because the replayed candidate $X_C$ shares the same execution-instance format as $X$, engineers can evaluate not only the scalar gain $\delta$, but also how the edit shifts critical-path shares, pipeline bubbles, and communication overlap using Section~\ref{sec:observe}'s passes.

\begin{algorithm}[!htb]
\caption{What-if estimation based on the symmetric experiment}\label{alg:sim}
\begin{algorithmic}[1]
\Require Measured execution instance $X$: node set $\mathcal{V}$, $\pred(v)$, measured $s_v$, $e_v$, $d_v$, $r_v$ of each node, with each collective participant split into a zero-duration arrival/barrier node ($d_v = 0$) and a communication body ($d_v = c_p$; Section~\ref{sec:cap-model}); shared transformation $\Phi_S$ and candidate transformation $\Phi_T$ (each maps an execution instance to a new one); metric $M$ (maps an execution instance to a scalar)
\Ensure Relative reduction $\delta$ (scalar; positive means faster)
\AlgPhase{Step 1: fix start gaps on the measurement}
\State $g^+_v \gets \max(0,\ s_v - r_v)$ for each $v \in \mathcal{V}$ \Comment{kept fixed; synthetic nodes inherit gaps (App.~\ref{app:sim})}
\State \textbf{if} $|T_{\text{end}}(\Call{Replay}{X}) - T_{\text{end}}(X)| > 0.1\% \cdot T_{\text{end}}(X)$ \textbf{then abort} \Comment{replay must reproduce $X$}
\AlgPhase{Step 2: replay Baseline and Candidate}
\State $X_B \gets \Call{Replay}{\Phi_S(X)}$;\quad $X_C \gets \Call{Replay}{\Phi_T(\Phi_S(X))}$ \Comment{differ only in $\Phi_T$}
\State $\delta \gets \big(M(X_B) - M(X_C)\big) / M(X_B)$;\quad \Return $\delta$ \Comment{Eq.~\eqref{eq:symexp}}
\AlgSep
\Function{Replay}{$Y$} \Comment{$Y$: execution instance with durations $d^*_v$; returns replayed times}
  \ForAll{$v$ in $Y$, in topological order} \Comment{$d^*_v$: measured, $0$ for barrier nodes, or set by a transformation}
    \If{$\pred(v) = \emptyset$} \ $s^*_v \gets s_v$ \Comment{roots keep their measured start}
    \ElsIf{$v$ is a communication body} \ $s^*_v \gets \max_{u \in \pred(v)} e^*_u$ \Comment{replayed rendezvous $\rho^*_K$; no gap}
    \Else \ $s^*_v \gets \max_{u \in \pred(v)} e^*_u + g^+_v$
    \EndIf
    \State $e^*_v \gets s^*_v + d^*_v$ \Comment{Eq.~\eqref{eq:replay}; for a barrier node, $e^*_v = s^*_v$ marks arrival}
  \EndFor
  \State merge each split collective $(a_p, b_p)$ back into $[s^*_{a_p}, e^*_{b_p}]$;\quad \Return $Y$ with times $\{(s^*_v, e^*_v)\}_v$
\EndFunction
\end{algorithmic}
\end{algorithm}

%% file: sections/implementation.tex
\section{Implementation}\label{sec:impl}

Deploying MGraph in production requires keeping framework rules decoupled from the core engine while keeping both runtime telemetry and multi-million-node analysis lightweight. MGraph implements its analysis engine in Python and pairs it with EventTracker and KernelTracker inside the training process. Its graph core---the three-level IR, cross-rank and cross-level alignment, and all measurement and transformation passes---is framework-agnostic, whereas configuration parsing, declarative operation definitions, and pipeline schedule builders live in a thin adaptation layer. Our Megatron-LM adapter defines standard operations covering dense, MoE, multi-token prediction, and vision-encoder layers, along with a shared set of schedule builders for 1F1B, interleaved 1F1B, and combined 1F1B. Onboarding a new Megatron-LM job on these schedules requires only enabling EventTracker and KernelTracker, supplying the job configuration and rank-to-machine mapping, and declaring any custom operations; supporting a new framework or schedule touches only this adaptation layer. Below, we describe how MGraph keeps runtime collection low-overhead (Section~\ref{sec:tracker}) and cluster-scale analysis fast (Section~\ref{sec:engineering}).

\subsection{Continuous data collection}\label{sec:tracker}

OperationIR timings come from EventTracker, which runs continuously in production at a configurable step-sampling interval so MGraph captures both ongoing bottlenecks and sudden slowdowns without requiring separate profiling runs. On non-sampled steps, EventTracker skips timing instrumentation altogether. On sampled steps, EventTracker records start and end device events directly on each operation's stream, plus step-boundary anchors for the shared clock (Section~\ref{sec:align-cross}). It avoids mid-step host--device synchronization by deferring all elapsed-time queries until after the step finishes. To minimize per-step overhead (Section~\ref{sec:eval-cost}), name-indexed event pooling reuses device-event handles across steps, and on-demand activation instruments only code branches that actually execute (when online timeout detection is enabled, a separate asynchronous C++ background thread handles polling; Appendix~\ref{app:engineering}). Routine production sampling pairs these OperationIR timings with lightweight workload counters (MoE token counts and causal-attention compute) and standard device telemetry, producing regular multi-layer snapshots whose visibility into brief spikes depends on the sampling interval. High-frequency clock logs remain triggered on demand only during targeted hardware drill-down.

KernelIR traces come from KernelTracker, a lightweight in-process tracer built with a C Proxy and a Rust Core atop the vendor Profiling Tools Interface (Appendix~\ref{app:engineering}). It starts and stops collection dynamically at iteration boundaries, avoiding the heavy overhead of external profilers. At each host kernel launch, KernelTracker captures a low-overhead Python call stack and maps correlated CUDA launches and GPU kernel intervals back to their source locations. Combining these mappings with the host submission timeline, device execution intervals, and inter-stream dependencies exposes host-submission idle and helps pinpoint the stalling modules and code (Sections~\ref{sec:observe} and~\ref{sec:diag}). To bound collection and storage costs, production defaults to routine sampling on selected head and tail ranks and supports signal-triggered full-rank collection.

\subsection{Scaling the analysis}\label{sec:engineering}

A single sampled step across thousands of GPUs expands into tens of millions of OperationIR nodes. MGraph keeps memory use and analysis latency low while preserving exact semantics through two levels of optimization. First, it avoids redundant work via \emph{compile once, bind many times} and \emph{on-demand binding}: MGraph caches the shared-pattern topology (Section~\ref{sec:graph-compile}) separately from runtime timings so repeated observation, diagnosis, and simulation runs on the same job reuse one compact compiled graph (Section~\ref{sec:eval-cost}). During diagnosis, MGraph keeps the full static topology in memory without loading all timing records up front. As backtracking walks the blocking path, it lazily fetches timings only for visited nodes, along with the predecessors and same-identity peers needed for ready times and peer references. Diagnosis cost therefore scales with the blocking subgraph rather than the whole cluster.

Second, whole-graph observation passes exploit \emph{copy-on-write parallelism along topological boundaries}. MGraph forks worker processes that share the read-only in-memory graph and split work across self-contained subgraphs without cross-worker communication, matching single-process results exactly. Specifically, duration and start-gap extraction partitions by rank (returning compact numeric arrays for exact global quantiles and Tukey fences), collective rendezvous analysis partitions by parallel scope (keeping all participants together for $\rho_K$ in Eq.~\eqref{eq:rendezvous}), and critical-path search $P$ (Section~\ref{sec:observe}) partitions by PP group (one rank per stage, matching explicit cross-rank edges). Phases that would serialize millions of fine-grained Python objects across processes stay single-process to avoid IPC overhead (Appendix~\ref{app:engineering}). Finally, during on-demand kernel drill-down, MGraph hides trace-processing latency by overlapping background kernel-trace export and KernelIR construction with foreground operation-level passes, while running kernel attribution and trace rendering in parallel across ranks (Section~\ref{sec:eval-cost}).

%% file: sections/evaluation.tex
\section{Evaluation}\label{sec:eval}

We evaluate MGraph on internal production clusters from the bottom of the stack up, answering five questions:
(1)~Are compiled dependencies, rate-corrected clocks, and submission-order kernel attribution accurate enough to support upper-level analyses (Section~\ref{sec:eval-base})?
(2)~Can dependency-aware observation uncover hidden bottlenecks and close the loop with simulation and deployment (Section~\ref{sec:eval-cases})?
(3)~When a fail-slow fault spreads across hundreds of peers, can diagnosis pinpoint the faulty machine and separate GPU compute slowdowns from host-side stalls (Section~\ref{sec:eval-diag})?
(4)~How well does symmetric replay match deployment outcomes, and what breaks when individual mechanisms---including gap preservation---are removed (Section~\ref{sec:eval-sim})?
(5)~Do collection overhead, analysis latency, and graph memory scale from multi-thousand-GPU production runs to 100K-GPU graph compilation (Section~\ref{sec:eval-cost})?

\subsection{Experimental setup}\label{sec:eval-setup}

Our evaluation spans internal production LLM training workloads on multi-thousand-GPU clusters under hybrid pipeline, tensor, context, expert, and data parallelism. Jobs~A, B, and~C are large-scale MoE pre-training workloads using the combined 1F1B schedule; Job~D is a long-sequence multimodal reinforcement learning workload. All optimization studies and both fault incidents come from live production runs: we measure actual optimization gains from stabilized throughput after enabling each optimization, and verify fault diagnoses against cluster operators' independent hardware checks. Controlled clock-locking injections run on a dedicated smaller job, while the synthetic configurations up to 100K GPUs in Section~\ref{sec:eval-cost} extrapolate production parallelism dimensions without binding runtime traces.

For each job, all simulation variants start from the same measured step with fixed subgraph scope and node costs, varying only $\Phi_T$. Simulation reports the relative reduction $\delta = (L_{\text{Baseline}}-L_{\text{Candidate}})/L_{\text{Baseline}}$ in the \emph{steady-state critical path} $L$ ($M=L$ in Eq.~\eqref{eq:symexp}): after replaying the steady-state subgraph (with collective rendezvous and, when enabled, preserved start gaps $g^+_v$) and merging updated barrier waits back into their collectives, $L$ measures the duration-weighted longest path $|P|$ (Algorithm~\ref{alg:cp}), matching the critical-path metric used in post-deployment observation. In production, we measure the relative increase $\gamma$ in stabilized per-GPU effective TFLOPs; at fixed per-step FLOPs, raising throughput by $1+\gamma$ cuts full-step time by $1 - 1/(1+\gamma) = \gamma/(1+\gamma)$ (e.g., $+4.6\%$ TFLOPs equals a $4.4\%$ time reduction), up to steady-state versus full-step scope differences. To avoid post-hoc tuning, Table~\ref{tab:sim-validation} retains the five original predictions made before deployment under our earlier gap-free (\emph{compact}) replay, whereas Table~\ref{tab:sim-ablation} isolates gap preservation and other mechanisms on a single sampled step; magnitudes across the two tables are thus not directly comparable.

\subsection{Foundation accuracy}\label{sec:eval-base}

Because observation, diagnosis, and simulation all build on compiled dependencies (Section~\ref{sec:graph}), the rate-corrected shared clock (Section~\ref{sec:align-cross}), and submission-order kernel attribution (Section~\ref{sec:align-vertical}), we first validate the accuracy and operating limits of these three primitives.

\paragraph{Dependency consistency.}We verify compiled edges at two levels. Within a rank, we reconstruct the ground-truth kernel dependency DAG on a production step across dozens of profiled ranks from GPU stream order and cross-stream event waits. All 554K checkable intra-rank OperationIR edges (where both endpoints have attributed kernels) are reachable in this kernel DAG, with zero timestamp inversions. Across ranks, a valid dependency requires each node to start after its predecessors finish ($s_v \ge r_v$); a negative start gap ($s_v - r_v < 0$) beyond clock tolerance would indicate either a false edge or a clock-alignment error. Across 9 evaluated production jobs, 8 show zero such violations and the ninth shows only 0.0044\%. These checks confirm that every compiled edge holds at runtime (no spurious edges), but cannot rule out missing dependencies: an unmodeled wait never violates timestamp order and instead shows up as a larger start gap.

\paragraph{Clock alignment.}Participants leave a synchronous collective barrier nearly together, so their exit-time spread upper-bounds cross-rank clock error. Over a 56\,s production step, zero-point shifting alone drifts by 0.4--0.5\,ms, whereas adding rate correction $\kappa_r$ eliminates the linear drift and holds the spread steady around 0.38\,ms. This $\sim$0.38\,ms noise floor sits two orders of magnitude below real fault delays (tens of milliseconds to over a second per operation; Section~\ref{sec:eval-diag}).

\paragraph{Kernel attribution.}Across 7.85 million traced GPU activities, submission-order attribution reproduces the device profiler's native annotation-range mapping identically, confirming that lightweight correlation-ID bracketing introduces no attribution drift. By contrast, naive execution-time overlap misassigns 6.2\% of kernels, accounting for 19.8\% of total kernel duration.

\subsection{End-to-end optimization cases}\label{sec:eval-cases}

We next show how MGraph closes the production optimization loop, from uncovering bottlenecks and simulating candidate fixes to verifying deployed gains and diagnosing any remaining gap. We examine two complementary cases on combined 1F1B MoE jobs---one targeting cross-rank load skew, the other intra-rank stream overlap---followed by two additional deployed fixes.

\subsubsection{Case 1: MoE load balancing and frequency throttling}\label{sec:case-power}

\paragraph{Observation: cross-machine token imbalance.}Because MoE dispatch and combine synchronize across the entire EP group, every rank waits at the barrier for the most heavily loaded rank's expert MLP. Our intra-host balancer (an improved variant of UltraEP~\citep{ultraep}) equalizes routed tokens across GPUs inside each server. However, binding workload-layer token counts onto expert MLP nodes and aggregating by physical host reveals severe cross-machine skew: the host-level peak-to-mean token ratio $\lambda$ reaches a p50 of 1.27, a p90 of 1.61, and a tail near $\sim$3.

\paragraph{Simulation.}Before estimating speedup, we check whether expert MLP duration actually scales with token load by fitting $\hat d(n)=\alpha n+\beta$ (Figure~\ref{fig:moe-fit}). Even when a rank receives up to $\sim$2$\times$ the average token count, its duration scales linearly with load. In the shorter forward pass, occasional kernel-recompilation spikes add variance (Section~\ref{sec:case-other}), giving a coefficient of determination $R^2 = 0.53$ (the fraction of duration variance explained by the linear fit). In the longer backward pass, the linear fit explains 88\% of the variance ($R^2 = 0.88$), with small fixed overhead $\beta$. This confirms two things: slow expert MLPs come from extra tokens rather than throttled hardware, and under ideal balancing (every rank receiving the mean load $\bar n$), linearity lets us approximate each rank's balanced duration by its EP group's empirical mean. Because concurrent streams and shifting critical paths prevent summing per-layer savings analytically (Appendix~\ref{app:sim}), we replace each EP group's expert MLP durations and MoE collective communication bodies ($c_p$) with their measured group means and run replay. This predicts a 4.3\% steady-state critical-path reduction, which serves as an upper bound since online balancing cannot equalize tokens perfectly.

\fig[!htb]{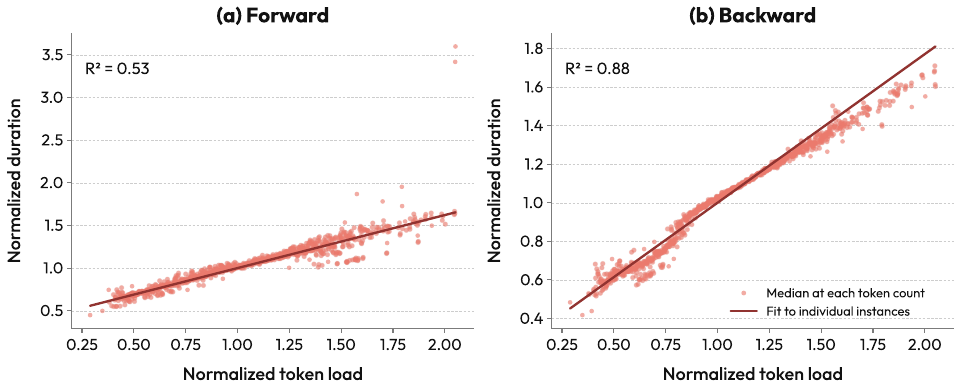}{Expert MLP duration versus routed token count with linear fits: (a)~forward; (b)~backward. Plotted points show per-count medians normalized by mean token count and duration; regressions and $R^2$ are computed over raw node instances.}

\paragraph{Deployment and gap diagnosis.}Deploying cross-machine load balancing cut the p50 peak-to-mean token ratio from 1.27 to 1.05, yet stabilized per-GPU effective TFLOPs rose by only $\sim$1.0\%---far below the 4.3\% steady-state upper bound. Comparing pre- and post-deployment execution instances node by node revealed an unexpected side effect: expert MLPs shortened as predicted, but the attention operations immediately following them slowed down. Aligning GPU clock telemetry with those OperationIR intervals exposed the cause. Before balancing, barrier waits gave the GPU brief idle gaps; once those waits disappeared, high-power expert GEMMs ran back-to-back and triggered power and thermal throttling. As a result, median GPU core frequency during backward dropped to $\sim$76\% of maximum ($\sim$20 percentage points below forward's $\sim$96\%), slowing down the following attention weight-gradient kernels (duration-to-frequency Spearman correlation $-0.86$).

We reproduced this sequence on an isolated single-layer benchmark with 10\,kHz clock sampling, confirming the correlation (Spearman $-0.94$). Replacing the default library GEMM with a die-aware GEMM reduced compute-phase throttling, shortening a forward--backward unit by 3.5\% on the benchmark and delivering an additional $\sim$2.6\% effective TFLOPs gain in production on top of load balancing ($\sim$3.6\% combined). The remaining gap to the 4.3\% historical bound reflects residual routing skew (p50 = 1.05), unaccelerated non-steady phases, and compact scheduling in that replay. Because workload counters, operation timings, and GPU clock series attach to the same graph nodes, the simulation-to-deployment gap turned directly into an actionable hardware fix.

\subsubsection{Case 2: early execution of attention backward}\label{sec:case-expose}

\paragraph{Observation: exposed communication despite stream concurrency.}Combined 1F1B overlaps attention backward with combine forward, and dispatch backward with expert MLP forward, on separate streams. Yet critical-path attribution on Job~A shows that attention backward (24.4\%) and dispatch backward (23.5\%) remain the top two contributors to $|P|$ (Figure~\ref{fig:expose}(a)). Pairing each with its concurrent operation explains why (Figure~\ref{fig:expose}(b)): attention backward (11.9\,ms) outlasts combine forward (9.9\,ms; ratio $1.20\times$), leaving its tail exposed, whereas expert MLP forward (2.5\,ms) is much shorter than dispatch backward (11.3\,ms; compute-to-comm ratio $0.22\times$), leaving a long idle window on the compute stream. Moving gradient-independent work out of attention backward into that compute-stream window can therefore shorten the exposed attention tail and hide dispatch transfer at the same time---provided the unhidden dispatch time is real data transfer rather than barrier waiting.

Reordering local compute can only overlap real data transfer, not time spent waiting for slower peers at a barrier. Yet raw MoE collective intervals include substantial barrier wait---3.6\%, 13.8\%, and 24.8\% in warm-up, steady state, and cool-down on one production job (peaking at 40.8\% for cool-down backward combine)---so measuring overlap on raw intervals would misstate the true headroom. Stripping barrier wait via Eq.~\eqref{eq:rendezvous} and measuring overlap only on the communication body (Eq.~\eqref{eq:overlap}) separates jobs with real headroom from those without (Figure~\ref{fig:expose}(c)): steady-state dispatch-backward coverage is only 50.4\% on Job~A and 31.7\% on Job~C, whereas Job~B already reaches 94.8\%, leaving almost no unhidden transfer to reclaim.

\fig{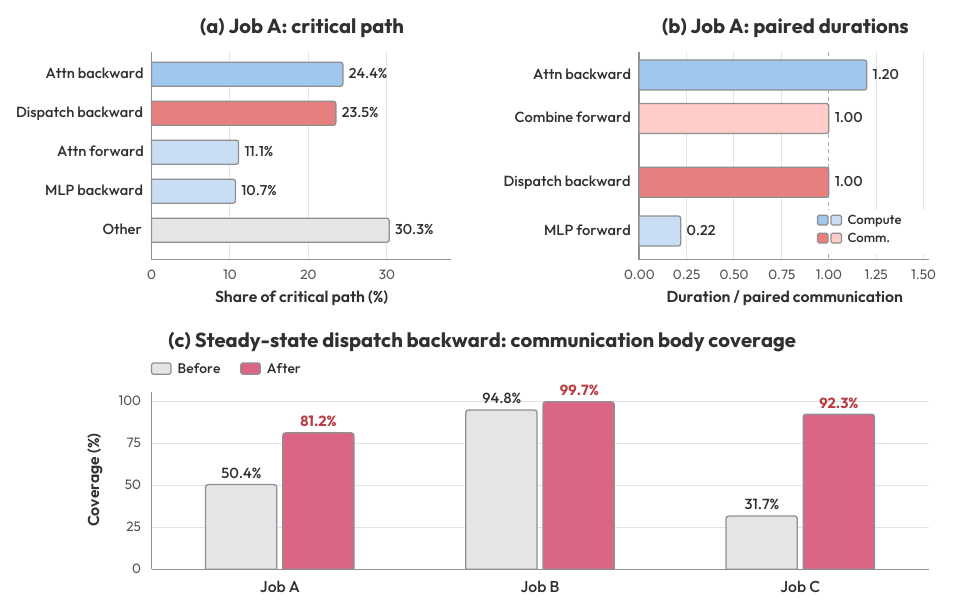}{Exposed communication in combined 1F1B. (a)~Critical-path composition on Job~A; (b)~mean durations of the two concurrent compute--communication pairs on Job~A, ordered to match the top two rows of~(a) and normalized by each pair's raw communication interval (including barrier wait); (c)~steady-state dispatch-backward overlap coverage across Jobs~A--C before and after deployment, computed over the communication body without barrier wait.}

\begin{figure}[tbp]\centering
\begin{minipage}[c]{0.52\linewidth}\centering\includegraphics[width=\linewidth]{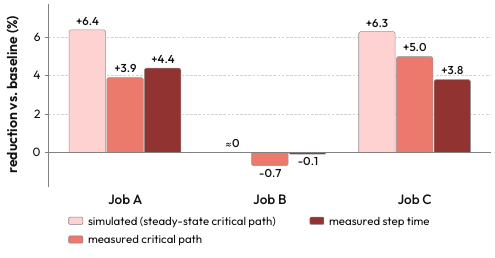}\end{minipage}\hfill
\begin{minipage}[c]{0.44\linewidth}
\caption{Simulated versus deployed reductions for early execution of attention backward (positive values denote speedups). Light pink: simulated steady-state critical-path reduction; coral: post-deployment measured critical-path reduction; dark red: full-step time reduction converted from effective TFLOPs.}
\label{fig:simval}\end{minipage}
\end{figure}

\paragraph{Simulation.}Two parts of attention backward---activation recomputation and, where enabled, KL-divergence backward---do not need incoming gradients from the previous pipeline stage and can run earlier, overlapped with dispatch backward. Because existing instrumentation records attention backward as one single node, we apply our symmetric-experiment setup (Section~\ref{sec:sim}): the shared transform $\Phi_S$ splits each attention-backward node 50:50 in duration on both Baseline and Candidate to represent the movable portion, while the candidate transform $\Phi_T$ removes the incoming-gradient edge from the first half so it can run in the idle compute window. Replaying both graphs predicts steady-state critical-path reductions of 6.4\% on Job~A and 6.3\% on Job~C, but $\approx$0 on Job~B (Figure~\ref{fig:simval})---consistent with Job~B's already high 94.8\% baseline coverage.

\paragraph{Deployment and validation.}In production, the remaining in-place attention-backward duration dropped by $\sim$25\%--32\% across all three jobs. Steady-state dispatch-backward coverage rose from 50.4\% to 81.2\% on Job~A and from 31.7\% to 92.3\% on Job~C (Figure~\ref{fig:expose}(c)), shortening the measured steady-state critical path by 3.9\% and 5.0\% (Figure~\ref{fig:simval}) and lifting full-step effective TFLOPs by 4.6\% and $\sim$4\% (4.4\% and $\sim$3.8\% full-step time reductions), respectively. Deployed gains sit modestly below the 6.4\% and 6.3\% predictions because the 50\% split slightly overstates movable work and non-steady phases stay unchanged. On Job~B, although coverage reached 99.7\%, both measured critical path ($-0.7\%$) and full-step duration ($-0.1\%$) remained flat within measurement noise, confirming that simulation screened out an unproductive edit before deployment.

\subsubsection{Additional production optimizations}\label{sec:case-other}

Two further deployed fixes followed the same workflow. First, on the long-sequence multimodal RL Job~D, removing sequence padding equalized raw token counts across CP ranks, yet correlating attention duration against causal-mask compute area exposed severe compute skew. Simulating a dynamic CP chunk layout predicted a 5.6\% steady-state critical-path reduction, and production deployment raised effective TFLOPs by 7.8\%. Second, checking the outlier points far above the expert MLP load--duration line (Figure~\ref{fig:moe-fit}(a)) revealed rare stalls lasting hundreds of milliseconds: when tensor indices overflowed \code{int32}, a clamp kernel triggered on-the-fly recompilation. Switching to wider indices eliminated these tail spikes. Because this fix was deployed together with other operator optimizations (4.5\% combined speedup), Table~\ref{tab:sim-validation} lists its standalone gain as unquantified. Beyond the cases detailed above, MGraph has also guided additional production improvements in routine iteration, including Muon compute load balancing, microbatch load balancing, and PP bubble optimization.

\subsection{Production fault diagnosis}\label{sec:eval-diag}

Beyond steady-state bottlenecks, live training jobs suffer sudden fail-slow regressions in which one degraded component stalls the entire cluster. We evaluate Algorithm~\ref{alg:diag} on two live production incidents with distinct root causes: a GPU-throttling fault on hundreds of GPUs and a host-CPU fault on thousands of GPUs (Table~\ref{tab:diag}; end-to-end diagnosis scaling appears in Section~\ref{sec:eval-cost}). In both workloads, expert MLPs contain no internal collectives ($\mathrm{ETP} = 1$), while attention wraps CP collectives. Across both incidents, dependency backtracking shrinks millions to tens of millions of OperationIR nodes by 670$\times$--7{,}000$\times$ to a compact blocking subgraph across $\sim$100 affected ranks (illustrated for Fault~A in Figure~\ref{fig:diag-gpu}(a)), and peer comparison concentrates $\ge$99.4\% of root-cause graph nodes onto one physical machine.

\begin{table}[tbp]\centering\small
\caption{Diagnosis summary across two live production regressions}
\label{tab:diag}
\begin{tabularx}{\linewidth}{>{\raggedright\arraybackslash}p{11.5em}>{\raggedright\arraybackslash}X>{\raggedright\arraybackslash}X}
\toprule
\textbf{Stage and metric} & \textbf{Fault A: single throttled GPU (hundreds of GPUs)} & \textbf{Fault B: whole-machine host jitter (thousands of GPUs)} \\
\midrule
Step time regression & $40\,\mathrm{s}\rightarrow 150\,\mathrm{s}$ & $30\,\mathrm{s}\rightarrow 80\,\mathrm{s}$ \\
OperationIR size (nodes / edges) & 2.23\,M / 3.28\,M & 30.78\,M / 56.72\,M \\
Blocking subgraph $\mathcal{B}$ (share of graph) & 3,342 (0.15\%) & 4,426 (0.014\%) \\
Root-cause graph nodes $|\mathcal{R}|$ & 1,709 & 1,600 \\
Dominant root-cause component & Duration excess $\Delta d_v$ ($\sim$95\%) & Start-gap excess $\Delta g_v$ ($\sim$75\%) \\
Top-machine share of $\mathcal{R}$ & 99.5\% (1 GPU on the host) & 99.4\% (all GPUs on the host) \\
Operator hardware check & Severe single-GPU clock throttling & Memory ECC storm saturating host CPU interrupts \\
\bottomrule
\end{tabularx}\end{table}

\subsubsection{Fault A: single throttled GPU}

MGraph isolates a 3.75$\times$ cluster-wide slowdown to a single throttled GPU. Within $\mathcal{B}$, 99.5\% of the 1,709 root-cause graph nodes lie on one rank $r_A$, and $\sim$95\% of root-cause delay comes from duration excess $\Delta d_v$ on pure-compute operations such as expert MLP. Checking the load--duration fit (Section~\ref{sec:diag}) rules out routing skew: only $r_A$'s PP stage shows a collapsed regression ($R^2=0.05$), which recovers to a peer median of $R^2=0.94$ once $r_A$ is excluded (Figure~\ref{fig:diag-gpu}(b)). Although $r_A$ processes only 89\% of the peer-average token count, its per-token execution slope is nearly $8\times$ the peer mean ($1.49$ vs.\ $0.19$\,ms per $10^3$ tokens; Figure~\ref{fig:diag-gpu}(c)), making its MLP backward run $7.1\times$ slower than peers. Because the other GPUs on the same host run normally, Table~\ref{tab:fault} (upper-left cell) classifies the incident as single-GPU compute degradation, matching cluster operators' hardware inspection confirming severe thermal and power throttling on that GPU.

In $r_A$'s PP stage (which finished 98.4\,s late), the root-cause graph nodes in $\mathcal{R}$ account for 43.7\,s (44.4\%) of the delay. Almost all of the remaining local delay sits inside $\mathcal{B}$ on non-root nodes (47.4\,s vs.\ only 7.3\,s outside $\mathcal{B}$), with 47.2\,s concentrated on attention operations. Because OperationIR times each attention node as one outer interval covering internal CP collectives, it cannot tell local compute slowdown apart from waiting for CP peers; Algorithm~\ref{alg:diag} therefore leaves those nodes unlabeled. This is intentional: diagnosis aims to pinpoint \emph{where delay originates} with high precision, rather than to divide 100\% of the slowdown across nodes.

\fig[!b]{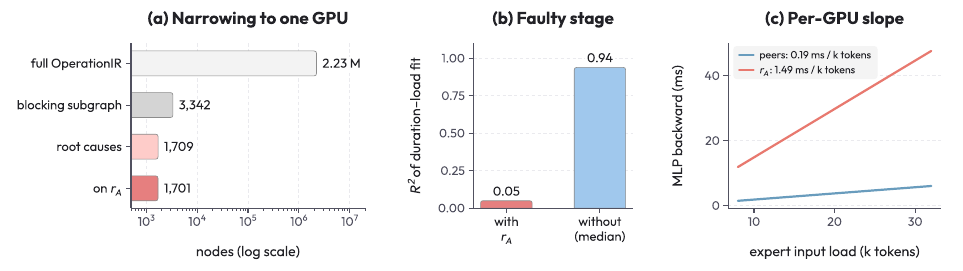}{Diagnosis of Fault~A. (a)~Order-of-magnitude pruning from 2.23\,M nodes down to rank~$r_A$ (log scale); (b)~stage-level load--duration fit with and without $r_A$; (c)~per-token execution slope of $r_A$ versus healthy peers.}

\subsubsection{Fault B: whole-machine host-side jitter}

Across thousands of GPUs, start-gap excess pinpoints a 2.67$\times$ slowdown to one host's CPU, even when root-cause collectives appear shorter than peers. Unlike Fault~A, roughly 75\% of root-cause delay in Fault~B comes from start-gap excess $\Delta g_v$ (Figure~\ref{fig:diag-host}(a)): upstream prerequisites have finished, yet operations launch hundreds of milliseconds late. Because late entrants incur little or no barrier wait while peers idle for them, root-cause collectives can even appear \emph{shorter} than peer durations. For instance, rank $r_{B1}$'s combine backward launched 1,431.9\,ms late yet ran 104.3\,ms shorter than its peer mean; similarly, rank $r_{B2}$'s preprocessing (\code{pre\_process}) forward launched 853.5\,ms late with only 3.5\,ms of extra duration (Figure~\ref{fig:diag-host}(c)). Spatially, root causes span \emph{all} GPUs on one server (Figure~\ref{fig:diag-host}(b)), matching the lower-right cell of Table~\ref{tab:fault} (shared host-side bottleneck). Cluster operators independently confirmed a correctable memory ECC storm saturating the host CPU with hardware interrupts---a fault invisible to duration-only monitors.

\fig{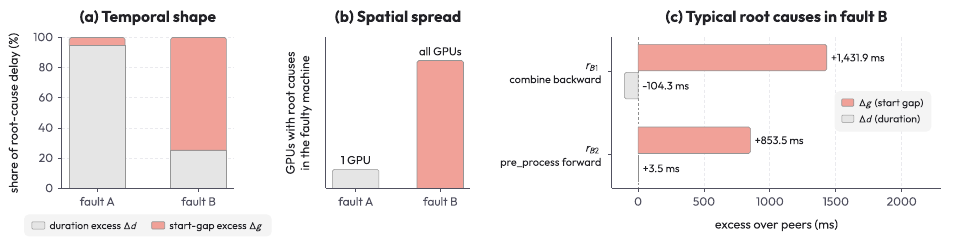}{Contrasting evidence profiles of Faults~A and~B. (a)~Breakdown of root-cause delay into duration versus start-gap excess; (b)~number of affected GPUs on the top-ranked machine; (c)~duration and start-gap excesses of two representative Fault~B root-cause graph nodes.}

\subsubsection{Baselines and robustness}

\paragraph{Comparison against baselines and ablations.}Simpler baselines miss the root cause on both incidents. Sorting ranks solely by operation duration (or cross-rank z-score) ignores dependencies: on Fault~A, it cannot separate $r_A$ from the 101 victim ranks waiting on it, and on Fault~B it misses host-CPU launch stalls altogether. Coarse stage-level replay, such as Stragglers~\citep{stragglers}, operates on whole microbatch passes and cannot separate slow ranks from waiting peers when CP and EP collectives synchronize inside every transformer layer. Removing either core mechanism from Algorithm~\ref{alg:diag} also breaks diagnosis. Dropping start gaps and scoring only duration excess ($\Delta d_v$) misses 39.1\% (625/1,600) of Fault~B's root-cause graph nodes and mislabels host-CPU stalls as GPU slowdowns. Dropping backtracking and scanning the entire graph instead of the blocking subgraph $\mathcal{B}$ hides the real fault in off-critical-path noise: the top host's lead falls to 4.6\% on Fault~A, and top hosts drop to 1.6\% each on Fault~B. It also disables on-demand binding, increasing Fault~B's diagnosis time from tens of seconds to 2.6\,hours (scanning all 30.78\,M graph nodes instead of 4,426; Section~\ref{sec:eval-cost}).

\paragraph{Controlled fault injection and threshold sensitivity.}Beyond severe slowdowns, MGraph reliably detects mild ones and is insensitive to threshold settings. To test mild degradations, we locked one GPU's core clock to four lower frequencies on a dedicated job, causing steady-state step slowdowns of 2.4\%, 9.7\%, 35.5\%, and 126.0\%. In all four runs, MGraph ranked the throttled host first (80.0\%--100\% root-cause share) and placed the throttled GPU within the top two ranks, confirming accurate localization down to a 2.4\% slowdown. We also tested threshold sensitivity across 42 $(\tau, \theta)$ pairs ($\tau \in [0, 1]$\,ms, $\theta \in [0, 20]$\,ms) on Fault~A. The top-ranked host never changed ($\ge$88.2\% share), and the root-cause set $\mathcal{R}$ stayed nearly identical (Jaccard similarity $\ge 0.999$ for $\tau \le 0.1$\,ms and $\ge 0.936$ across $\theta \in [1, 10]$\,ms). This stability reflects a wide margin between normal noise and real faults: the default $\theta=2$\,ms sits cleanly between healthy p90 local delay (0.49\,ms) and $r_A$'s median delay (11.64\,ms), while per-operation fault delays far exceed both $\tau$ and the $\sim$0.38\,ms shared-clock noise floor (Section~\ref{sec:eval-base}). Thus, the default thresholds ($\tau=0.1$\,ms, $\theta=2$\,ms) generalize without per-job tuning.

\subsection{Simulation accuracy and ablations}\label{sec:eval-sim}

To test how reliably simulation guides production decisions---and which modeling choices matter most---we evaluate MGraph's replay engine in two ways. First, we compare all pre-deployment predictions against stabilized production gains across seven representative deployed optimizations (Table~\ref{tab:sim-validation}). Second, we turn off each of our three core replay mechanisms one at a time on the same sampled step (Table~\ref{tab:sim-ablation}) to measure the errors each prevents.

\begin{table}[!htb]\centering\footnotesize\setlength{\tabcolsep}{4.5pt}
\caption{Pre-deployment simulations versus stabilized production gains across seven representative optimizations. Simulated values report steady-state critical-path reduction under compact replay; deployed values report full-step time reduction $\gamma/(1+\gamma)$, with effective TFLOPs gain $\gamma$ in parentheses. The bottom two optimizations were identified by MGraph and deployed directly without prior simulation.}
\label{tab:sim-validation}
\begin{tabularx}{\linewidth}{l>{\raggedright\arraybackslash}Xccc}
\toprule
\textbf{Optimization (job)} & \textbf{Discovery signal} & \textbf{Simulated} & \textbf{Deployed (TFLOPs)} & \textbf{Direction} \\
\midrule
Early attention backward (A) & Critical path \& overlap coverage & 6.4\% & 4.4\% (+4.6\%) & Match \\
Early attention backward (B) & Critical path \& overlap coverage & $\approx$0 & $\approx$0 (no change) & Match \\
Early attention backward (C) & Critical path \& overlap coverage & 6.3\% & $\approx$3.8\% ($\approx$+4\%) & Match \\
CP dynamic chunk layout (D) & Load--duration correlation & 5.6\% & 7.2\% (+7.8\%) & Match \\
MoE load balancing & Cross-machine token skew & 4.3\%\textsuperscript{*} & $\approx$1.0\% ($\approx$+1.0\%) & Match \\
\midrule
Throttling mitigation & Multi-layer tracing of sim.--deploy gap & --- & $\approx$2.6\% ($\approx$+2.6\%)\textsuperscript{$\dagger$} & --- \\
Clamp recompilation fix & Outliers above load--duration fit & --- & Tail removed\textsuperscript{$\ddagger$} & --- \\
\bottomrule
\end{tabularx}
\par\smallskip\raggedright\footnotesize
* Upper bound assuming ideal EP-group balancing.\quad
$\dagger$ Incremental gain on top of MoE load balancing ($\sim$3.6\% combined).\quad
$\ddagger$ Deployed alongside other operator optimizations (4.5\% combined; Section~\ref{sec:case-other}); standalone gain unquantified.
\end{table}

\paragraph{Agreement with production deployments.}Table~\ref{tab:sim-validation} summarizes these seven representative production optimizations. The four independently measured ones---early attention-backward execution (up to 4.6\% across Jobs~A and~C), dynamic CP chunk layout (7.8\%), MoE load balancing ($\sim$1.0\%), and incremental throttling mitigation ($\sim$2.6\%)---each raise per-GPU effective TFLOPs by $\sim$1.0\%--7.8\%---already exceeding 15\% ($\sim$16\% combined) across these four cases alone, with further gains compounding from the additional deployed optimizations noted in Section~\ref{sec:case-other}. Across all five deployments with pre-deployment simulations, MGraph predicts the right direction (including screening out zero-gain Job~B), with a mean absolute difference of $\sim$1.9 percentage points against converted full-step time reductions. Two factors limit how closely simulated percentages match deployed numbers. First, five deployment pairs (four gains across three distinct techniques, plus Job~B where high overlap coverage already showed minimal headroom) show that simulation reliably screens whether a change helps, rather than ranking close alternatives. Second, these historical pre-deployment runs used compact replay ($g^+_v = 0$, prior to start-gap preservation in Table~\ref{tab:sim-ablation}), which together with unmodeled hardware side effects and steady-state scope explains the remaining gaps. For MoE load balancing, replacing durations with the EP group mean assumes ideal balancing and ignores the thermal throttling it triggered, which initially limited deployed gains to $\sim$1.0\% before throttling mitigation recovered $\sim$3.6\% combined (Section~\ref{sec:case-power}). On Job~D, by contrast, steady-state replay underestimates dynamic CP chunking because warm-up and cool-down phases outside $L$ also speed up.

\paragraph{Design ablations and modeling boundaries.}Table~\ref{tab:sim-ablation} turns off one replay mechanism at a time across three edits on the same sampled production step. Each mechanism prevents a specific kind of error. Without \emph{rendezvous semantics}, collectives are treated as fixed rank-local intervals whose wait times never adjust when peers arrive earlier or later; this turns MoE load balancing into a false $-0.83\%$ slowdown and overstates attention-backward splitting by $4.8\times$ ($2.80\%$ vs.\ $0.58\%$). Without \emph{start-gap preservation}, compact replay erases measured host-side launch delays as if they were free slack, overestimating MoE load balancing by $1.6\times$ ($10.33\%$ vs.\ $6.28\%$). Without \emph{symmetric experiments}, structural edits in $\Phi_S$ distort the comparison: splitting attention backward alone shifts the baseline path by $+0.25\%$, shrinking the measured $0.58\%$ gain by 43\% (to $0.33\%$) and creating a false $0.11\%$ slowdown on Job~B (versus $\approx$0 under symmetric replay). By contrast, for a rank-local compute speedup that neither changes graph structure nor shifts collective balance (speeding up attention backward by 20\%), all four variants agree closely (7.25\%--7.57\%), confirming that the errors above come specifically from collectives, launch gaps, and graph-structure edits. One modeling boundary remains: replay keeps the measured durations of untouched operations. If a measured interval already contains a one-off stall (such as the clamp recompilation spike in Section~\ref{sec:case-other}), that stall carries over into the candidate run unless replaced with a predicted or peer-average duration.

\begin{table}[!htb]
\centering\small
\caption{Simulation mechanism ablation: relative reduction of the steady-state critical path $L$ on one sampled production step (positive values indicate a shorter path; Full preserves start gaps, uses symmetric branches, and enforces collective rendezvous).}
\label{tab:sim-ablation}
\begin{tabularx}{\linewidth}{>{\raggedright\arraybackslash}X>{\centering\arraybackslash}p{4.0em}>{\centering\arraybackslash}p{5.5em}>{\centering\arraybackslash}p{6.8em}>{\centering\arraybackslash}p{6.2em}}
\toprule
\textbf{Simulated edit} & \textbf{Full} & \textbf{No start gap} & \textbf{No symmetric replay} & \textbf{No rendezvous} \\
\midrule
MoE load balancing (equalizing expert compute and collectives across EP) & 6.28\% & 10.33\% & 6.28\%\textsuperscript{*} & $-0.83\%$ \\
Split attention backward and schedule its leading half early & 0.58\% & 0.54\% & 0.33\% & 2.80\% \\
Speed up attention backward by 20\% & 7.28\% & 7.57\% & 7.28\%\textsuperscript{*} & 7.25\% \\
\bottomrule
\end{tabularx}
\par\smallskip\raggedright\footnotesize * Because $\Phi_S$ is the identity, symmetric comparison coincides with direct comparison.
\end{table}

\subsection{Overhead and scalability}\label{sec:eval-cost}

\begin{figure}[!htb]
\centering
\includegraphics[width=0.85\linewidth]{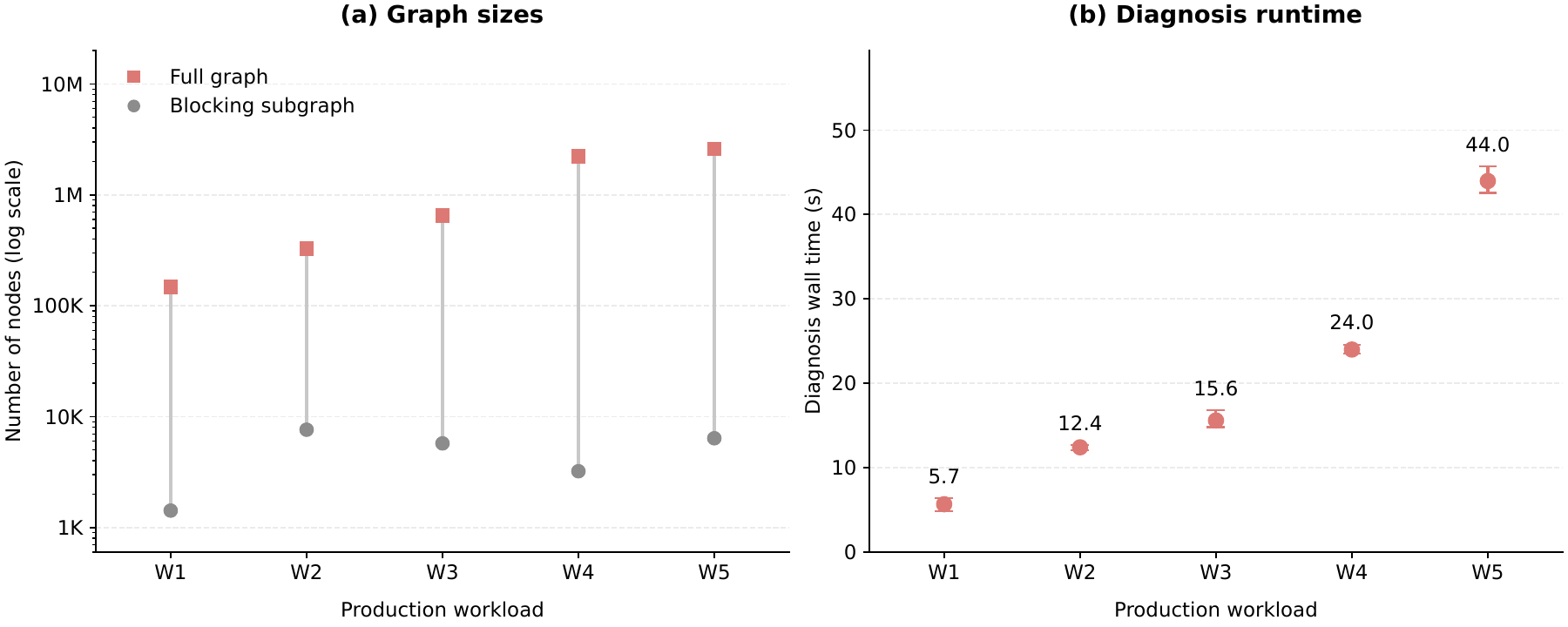}
\caption{End-to-end diagnosis latency across five production steps ordered by OperationIR graph size. Points and error bars show medians and full ranges over three fresh-process runs with a warm telemetry cache. Timings include graph reconstruction, exclude report rendering, and retain unresolved records as-is.}
\label{fig:diagnosis-scaling}
\end{figure}

To be practical in large-scale production, MGraph must keep training-time profiling overhead low, finish interactive analyses quickly, and compile and store all-rank graphs up to 100K-GPU scale. We evaluate the system design of Section~\ref{sec:impl} along all three dimensions: runtime collection overhead, end-to-end analysis latency (Figure~\ref{fig:diagnosis-scaling}), and offline graph compilation time and on-disk size (Table~\ref{tab:graph-scale}).

\paragraph{Runtime collection overhead.}Event pooling and on-demand activation cut EventTracker's end-of-step readback overhead from $\sim$2.5\% to $\sim$0.6\% on each sampled step; for kernel and call-stack collection, KernelTracker adds only a 0.38\% steady-state average step-time increase in collection mode (bypassing callbacks on non-collected steps), defaulting in production to routine sampling on selected head and tail ranks with signal-triggered full-rank collection. Periodic sampling amortizes these single-step costs across training steps: depending on the interval and workload, running full routine online sampling every 20 steps in production adds less than 0.1\% total end-to-end overhead. These numbers measure the default end-of-step readback mode; when EventTracker's optional asynchronous mode is enabled for online timeout monitoring (Appendix~\ref{app:engineering}), timings are polled in the background and can run on every step with negligible end-to-end step-time overhead (within normal step-to-step variance in our production tests).

\paragraph{Analysis latency.}Across five production steps with OperationIR graphs of 0.15--2.59\,M nodes (and blocking subgraphs of 1.42--7.62\,K nodes), median end-to-end diagnosis takes 5.7--44.0\,s, including warm-cache telemetry loading, graph reconstruction, on-demand binding, and peer comparisons (Figure~\ref{fig:diagnosis-scaling}). On a 3.8\,M-node step, full gap-preserving simulation replay finishes in 65\,s, plus 1.7\,s for slack and critical-path queries. For on-demand kernel analysis across dozens of ranks, a cold-cache run takes 310\,s in total, overlapping 203\,s of background kernel-trace export and KernelIR construction with operation-level passes.

\paragraph{Graph compilation and storage.}Pattern reuse keeps the number of stored patterns equal to the PP degree from $\sim$100 GPUs up to a synthetic 100K-GPU configuration (Table~\ref{tab:graph-scale}). Single-process graph construction takes 4.9\,s at 10K-GPU scale (29.1\,M graph nodes) and 41.8\,s at 100K-GPU scale (276.7\,M graph nodes)---scaling roughly linearly with total graph nodes---while taking only 4.0\,MB and 7.4\,MB on disk, respectively, over three orders of magnitude smaller than storing one graph per rank (an estimated 46.4\,GB). On a live thousand-GPU-class job, adding one-time metadata lookup (such as microbatch count) and writing the graph to disk brings total compilation time to about 34\,s.

\begin{table}[!htb]
\centering\small
\caption{Single-process graph build time (structure compilation only, excluding disk writes) and on-disk size of the all-rank execution dependency graph; ``No reuse'' estimates storing a separate graph per rank. The 10K- and 100K-GPU rows use synthetic configurations extrapolated from production parallelism dimensions without binding runtime traces.}
\label{tab:graph-scale}
\begin{tabularx}{\linewidth}{Xrrrr}
\toprule
\textbf{Scale} & \textbf{Total graph nodes} & \textbf{Build (s)} & \textbf{Storage} & \textbf{No reuse (est.)} \\
\midrule
$\sim$100 GPUs & 0.36\,M & 0.2 & 1.0\,MB & 64\,MB \\
$\sim$1,000 GPUs & 5.5\,M & 1.4 & 3.7\,MB & 0.9\,GB \\
10K-GPU scale & 29.1\,M & 4.9 & 4.0\,MB & 5.4\,GB \\
100K-GPU scale & 276.7\,M & 41.8 & 7.4\,MB & 46.4\,GB \\
\bottomrule
\end{tabularx}
\end{table}

%% file: sections/related_work.tex
\section{Related work}\label{sec:related}

Prior work spans trace observability, straggler diagnosis, and performance simulation, typically in separate tools with incompatible representations (Table~\ref{tab:related}). MGraph unifies all three workflows by compiling a static, all-rank dependency graph ahead of time and binding multi-layer telemetry onto it.

\begin{table}[!htb]
\centering
\caption{Comparison of MGraph with representative LLM training observability, diagnosis, and simulation systems.}
\label{tab:related}
\footnotesize
\setlength{\tabcolsep}{4.5pt}
\renewcommand{\arraystretch}{1.28}
\renewcommand{\tabularxcolumn}[1]{m{#1}}
\newcommand{\thead}[1]{\begin{tabular}[c]{@{}c@{}}#1\end{tabular}}
\newcommand{\tentry}[2]{\begin{tabular}[c]{@{}l@{}}#1\\[-2pt]{\scriptsize #2}\end{tabular}}
\newcommand{\syslink}[2]{\hyperlink{cite.#1}{#2}}
\begin{tabularx}{\linewidth}{@{}l>{\raggedright\arraybackslash}Xcccccc@{}}
\toprule
\textbf{Approach} & \textbf{Dependency source} & \thead{\textbf{All-rank}\\\textbf{deps.}} & \thead{\textbf{Cross-}\\\textbf{level}} & \textbf{What-if} & \thead{\textbf{Prod.}\\\textbf{sampling}} & \thead{\textbf{Host}\\\textbf{loc.}} & \thead{\textbf{No manual}\\\textbf{defs.}} \\
\midrule
\tentry{Single-process profilers}{\syslink{nsys}{Nsight}, \syslink{torchprof}{PyTorch Profiler}} & Timestamps & --- & $\circ$ & --- & --- & --- & \ding{51} \\
\tentry{Multi-rank analyzers}{\syslink{hta}{HTA}} & Timestamps & $\circ$ & $\circ$ & --- & --- & --- & \ding{51} \\
\tentry{Trace-driven replay}{\syslink{daydream}{Daydream}, \syslink{dpro}{dPRO}, \syslink{lumos}{Lumos}} & Runtime trace events & $\circ$ & $\circ$ & \ding{51} & --- & --- & $\circ$ \\
\tentry{Config-driven simulators}{\syslink{calculon}{Calculon}, \syslink{simai}{SimAI}} & Analytical config model & \ding{51} & --- & \ding{51} & --- & --- & $\circ$ \\
\tentry{Fault diagnosis systems}{\syslink{holmes}{Holmes}, \syslink{greyhound}{Greyhound}} & Comm.\ logs \& metrics & $\circ$ & --- & --- & \ding{51} & \ding{51} & $\circ$ \\
\tentry{Stage-level replay}{\syslink{stragglers}{Stragglers}} & Hand-coded stage rules & $\circ$ & --- & \ding{51} & \ding{51} & $\circ$ & $\circ$ \\
\midrule
\textbf{MGraph} & \textbf{Compiled config + op defs} & \ding{51} & \ding{51} & \ding{51} & $\circ$ & \ding{51} & --- \\
\bottomrule
\end{tabularx}
\par\smallskip\raggedright\footnotesize
\ding{51}: supported;\quad $\circ$: partial;\quad ---: unsupported.\quad
\emph{All-rank deps.}: explicit PP transfers and collective rendezvous across all ranks.\quad
\emph{Prod.\ sampling}: continuous production collection (MGraph: OperationIR continuous; KernelIR routinely sampled on head/tail ranks with signal-triggered full-rank collection).\quad
\emph{Host loc.}: isolates root causes to a physical machine.\quad
\emph{No manual defs.}: needs neither framework instrumentation nor hand-written operation/analytical models ($\circ$: needs one; ---: needs both).
\end{table}

\paragraph{Trace observability and multi-level attribution.}Single-process tools such as vendor GPU profilers~\citep{nsys,rocprof}, PyTorch Profiler~\citep{torchprof}, and Perfetto~\citep{perfetto} expose detailed device timelines. At multi-rank scale, HTA~\citep{hta} aggregates traces by operation name and time overlap, XProf~\citep{xprof} scales full-stack profiling across thousands of accelerators using compiler annotations and hardware-synchronized clocks, and Chakra~\citep{chakra} standardizes execution-trace schemas. Cross-layer identifier propagation draws on distributed request tracing~\citep{dapper,xtrace}, and our critical-path and clock-drift analyses build on classic parallel-program techniques~\citep{criticalpath,clockdrift}. Yet existing observability stacks lack an explicit all-rank dependency graph with deterministic vertical links from GPU kernels up to operations, workload counters, and hardware telemetry. MGraph fills this gap by compiling cross-rank dependencies from framework semantics, mapping kernels by host submission order instead of fragile time overlap, and pairing host-anchored timestamps with per-step rate correction for continuous production sampling.

\paragraph{Straggler detection and fault diagnosis.}Production training platforms---including MegaScale~\citep{megascale}, Llama~3~\citep{llama3}, ByteRobust~\citep{byterobust}, Aegis~\citep{aegis}, and SuperBench~\citep{superbench}---rely on fleet monitoring, health checks, and fault-tolerant recovery to detect and isolate faulty machines. Dedicated diagnosis tools go further along two directions: regression, profiling, and metric-correlation systems such as Minder~\citep{minder}, FLARE~\citep{flare}, Holmes~\citep{holmes}, Greyhound~\citep{greyhound}, and Eroica~\citep{eroica}, and collective or MPI wait-state analyzers such as Mycroft~\citep{mycroft}, C4~\citep{c4}, CCL-D~\citep{ccld}, and Scalasca~\citep{scalasca}. However, metric correlators lack an explicit propagation graph to separate culprits from stalled peers. Communication-centric detectors infer stragglers mainly from collective logs without backtracking across compute and communication dependencies, making host-side stalls that appear purely as start gaps (Section~\ref{sec:eval-diag}) hard to distinguish from GPU or network slowdowns. Complementing automated platform isolation, MGraph targets root-cause explanation by combining dependency backtracking, start-gap evidence, and workload-duration fits.

\paragraph{Stage-level dependency replay.}Closest to MGraph, Stragglers~\citep{stragglers} hand-codes stage-level parallelism rules and replays fleet traces to quantify straggler impact, likewise using dependencies to separate culprits from victims. MGraph extends this idea in three ways: (1)~it models intra-unit, multi-stream operations rather than whole stages, capturing combined 1F1B interleaving and MoE collectives; (2)~it treats start gaps as explicit host-side evidence and preserves them during replay, directly addressing the unmodeled launch delay that Stragglers identifies as its main replay error; and (3)~it pinpoints individual live incidents to a physical machine and $2\times 2$ fault class rather than summarizing fleet-wide distributions.

\paragraph{Performance simulation and what-if analysis.}Configuration-driven simulators---Calculon~\citep{calculon}, vTrain~\citep{vtrain}, Proteus~\citep{proteus}, ASTRA-sim~\citep{astrasim}, SimAI~\citep{simai}, Multiverse~\citep{multiverse}, and Charon~\citep{charon}---estimate performance for unseen parallelism plans and cluster designs, while Phantora~\citep{phantora} and Maya~\citep{maya} run unmodified framework code on emulated devices. On the empirical side, Coz~\citep{coz} pioneered single-process causal profiling, and trace-driven tools such as Daydream~\citep{daydream}, dPRO~\citep{dpro}, Lumos~\citep{lumos}, ATLAHS~\citep{atlahs}, and Echo~\citep{echo} reconstruct dependency or communication graphs from runtime traces for what-if replay. Both families face clear trade-offs: analytical models miss live runtime variance, whereas trace-driven replay relies on heavy kernel traces that cannot run continuously across thousands of GPUs. MGraph instead pairs a statically compiled graph with lightweight, sampled OperationIR timings, running simulation on the same graph used for diagnosis. With collective rendezvous semantics and symmetric experiments, it reliably screens optimizations under hybrid PP, EP, and CP, trading off predicting untested configurations from scratch for high-fidelity what-if edits around a live job.

%% file: sections/conclusion.tex
\section{Conclusion and future work}\label{sec:conclusion}\label{sec:limitations}

MGraph exploits a basic property of synchronous LLM training: static job configurations and framework semantics determine the operation-level dependency graph ahead of time. By separating offline graph compilation from multi-layer telemetry binding, MGraph unifies observation, root-cause diagnosis, and what-if simulation under a single timing model built on node durations and start gaps. With pattern reuse across symmetric ranks and on-demand binding, MGraph can compile 100K-GPU all-rank dependency graphs in megabytes of storage and complete single-step production diagnosis in seconds to tens of seconds. Deployed widely across our production training runs and day-to-day development, MGraph uncovers critical-path headroom hidden in per-rank timelines and turns gaps between simulated and deployed speedups into hardware leads---already driving over 15\% cumulative gains in per-GPU effective TFLOPs across production deployments, with further optimizations continuing to accumulate over time. On live regressions, it isolates cluster-wide slowdowns to a single faulty machine and cleanly separates GPU compute degradation from host-CPU launch stalls.

Looking ahead, we plan to extend MGraph along two directions. On the modeling side, we aim to move beyond static synchronous schedules to cover asynchronous pipelines and disaggregated RL workflows, add finer sub-operation and pairwise all-to-all attribution alongside workload-normalized and multi-fault-tolerant peer references, and integrate richer cost and memory-lifecycle models for untested configurations. On the workflow side, MGraph's structured passes and unified execution instances provide a natural foundation for agent-driven performance engineering, where observation passes already surface substantial critical-path and TFLOPs headroom on production workloads. We are integrating MGraph with our automated benchmarking pipeline to close an agent loop of \emph{observation} $\rightarrow$ \emph{optimization proposal} $\rightarrow$ \emph{simulation screening} $\rightarrow$ \emph{code implementation} $\rightarrow$ \emph{benchmarking} $\rightarrow$ \emph{re-observation}. Within this loop, an agent uses simulation to screen out no-gain changes before consuming cluster compute, and inspects the post-benchmark aligned graph to explain simulation-to-measurement gaps and identify shifted bottlenecks---moving large-scale training optimization from manual expert iteration toward continuous automation.

%% file: sections/appendix.tex
\section{Foundation and alignment details}\label{app:base}

This appendix provides the compilation invariants, communication categories, clock calibration rules, and kernel attribution rules referenced in Section~\ref{sec:base}.

\paragraph{Compilation invariants.}During structure compilation, MGraph checks that each PP stage schedules every (phase, microbatch, model chunk) tuple at most once in a single linear order with no branches or cycles. An emitted operation's observation key can differ from the fused scheduling unit that launches it (for instance, B2's MoE combine launched inside the combined 1F1B unit F5$\cdot$B2). Lowering therefore records unit-to-operation ownership explicitly instead of inferring it from logical coordinates. If a smaller timing interval falls strictly inside a parent operation's interval, MGraph folds it into the parent to avoid duplicate graph nodes and false serial edges.

\paragraph{Four communication-interval semantics.}Each operation definition declares one of four communication categories (Section~\ref{sec:graph-edges}), which controls how analysis passes interpret its measured interval $[s_p, e_p]$. Category~(1) operations are purely rank-local. Category~(2) operations wrap internal collectives (such as TP or CP inside attention) without inner timestamps. Category~(3) operations (such as MoE dispatch and combine) end when the local rank exits, so overlap and replay split them at the collective entry $\rho_K$ via Eq.~\eqref{eq:rendezvous}. Category~(4) operations finish only after the entire group exits. During diagnosis, \textsc{Entry} compares peer outer starts $s_p$ across Categories~(2)--(4)---serving as a conservative entry proxy for Category~(2)'s hidden collective---whenever valid peer timestamps support the comparison, while Step~3 excludes $\Delta d_v$ from root-cause evidence across all three communication categories.

\paragraph{Operations without statically provable edges.}Some asynchronous operations---such as optional weight synchronization in our UltraEP-based balancer~\citep{ultraep} and the background part of DP gradient reduction---have no statically fixed launch order in the pipeline schedule. MGraph still keeps their OperationIR nodes, measured durations, and owning scheduling units for summary statistics, without adding unverified dependency edges.

\paragraph{Pattern reuse invariants.}Per-rank graphs can be shared losslessly as reusable patterns because pattern nodes omit rank IDs, while intra-rank edges and pipeline ports store rank-local offsets. Global node IDs (rank plus local offset) are built on the fly during analysis. Cross-rank PP transfer edges are derived directly from pattern port tables and virtual-stage coordinates, using the same port-matching rule across PipelineIR and OperationIR.

\paragraph{Shared-clock calibration and validation.}Both per-step clock anchors rely on device-event completion: EventTracker reads host wall-clock time as $h^{\text{start}}_r$ right after rank $r$'s step-start device event finishes, and reads $h^{\text{end}}_r$ once its step-end device event finishes. Remaining error at each anchor comes from host polling latency after event completion plus inter-host NTP/PTP clock skew, and intra-step error varies linearly between the two anchors. If only the end anchor is missing, MGraph falls back to $\kappa_r = 1$ using the start anchor alone. If the start anchor is missing, timestamps are non-monotonic, or the fitted rate factor $\kappa_r$ differs from 1 by more than $1{,}000$\,ppm (0.1\%), MGraph rejects that rank's shared-clock mapping and leaves its records unresolved.

\paragraph{Submission-order kernel attribution.}Let $\mathrm{cid}_k$ be the monotonically increasing correlation ID of the device-runtime API call that launches device activity $k$. MGraph assigns $k$ to OperationIR node $o$ whenever $\mathrm{cid}^{\text{beg}}_o < \mathrm{cid}_k < \mathrm{cid}^{\text{end}}_o$, where $\mathrm{cid}^{\text{beg}}_o$ and $\mathrm{cid}^{\text{end}}_o$ mark the start and end device-event recordings of $o$'s window. To build KernelIR, MGraph replays each device stream in runtime call order: recording a device event marks the latest kernel on that stream, and waiting on that event adds a cross-stream edge to the waiting stream's next kernel. This single pass recovers both intra- and cross-stream kernel edges alongside operation windows. When nested windows overlap, attribution prefers the matching stream and then the innermost enclosing window; activities outside all windows remain explicitly unattributed.

\section{Pipeline bubble decomposition details}\label{app:observe}

In Algorithm~\ref{alg:bubble}, forward-only scheduling units belong to warm-up, fused forward--backward units to steady state, and backward-only units to cool-down. Ranks are partitioned into disjoint model groups, each spanning a contiguous block of $\max(\mathrm{TP}\cdot \mathrm{CP},\ \mathrm{ETP}\cdot \mathrm{EP})$ ranks per stage across all $\mathrm{PP}$ stages. Under interleaved 1F1B with virtual pipeline degree $V$, each steady-state unit covers one of a stage's $V$ model chunks, so $\bar d^{\text{unit}}_r$ equals $(d^{\text{fwd}}_r+d^{\text{bwd}}_r)/V$ and $B_{\text{theo}}$ recovers the standard $(\mathrm{PP}-1)(\bar d^{\text{fwd}}+\bar d^{\text{bwd}})/V$ scaling, where $\bar d^{\text{fwd}}$ and $\bar d^{\text{bwd}}$ are mean single-microbatch stage durations. Under combined 1F1B, steady-state fused units overlap compute with communication and thus run shorter than unoverlapped warm-up and cool-down units, making $B_{\text{theo}}$ a lower-bound baseline. Any remaining gap between measured bubbles and $B_{\text{theo}} + B_{\text{imb}}$---including extra warm-up idle time, end-of-step drain waits, and boundary-stage effects---is absorbed into the architectural residual $B_{\text{arch}}$.

\section{Self-inclusive peer reference}\label{app:diag}

In Step~2 of Algorithm~\ref{alg:diag}, the peer set $\mathcal{N}(v)$ includes $v$ itself. This avoids requiring a separate healthy baseline, keeps the reference well-defined on small parallel groups, and lets MGraph compute $\bar d^{\text{peer}}_v$ and $\bar g^{\text{peer}}_v$ once per peer group. Across $N = |\mathcal{N}(v)|$ valid peers with one slow rank, including $v$ shrinks its raw delay excess by a factor of $(N-1)/N$. In Fault~A, this shrinkage is under 2\%. When $N$ is small or several peers slow down together, the shrinkage is larger, making median or leave-one-out estimators more robust (Section~\ref{sec:limitations}).

\section{Simulation replay details}\label{app:sim}

\paragraph{Start-gap inheritance and collective recomposition.}During replay, $g^+_v = \max(0, s_v - r_v)$ is measured once against $v$'s original predecessors and held fixed; source nodes ($\pred(v) = \emptyset$) keep their measured $s_v$ as timeline anchors. New nodes created by transformation passes inherit $g^+_v$ from their source node. The one exception is consecutive fragments of the same measured parent---such as the second half of a split operation, or a communication body immediately after its barrier node---which receive $g^+_v = 0$ so the same gap is not counted twice. After replay, MGraph merges each split collective $(a_p, b_p)$ back into a single node spanning $[s^*_{a_p}, e^*_{b_p}]$ (duration $w^*_p + c^*_p$), restoring the unsplit graph schema and original semantic identities for downstream measurement passes. Unchanged nodes whose predecessors lack valid timings keep their measured intervals; if any participant in a split collective lacks valid timings, replay aborts rather than guessing.

\paragraph{Explicit release constraints.}Host or framework waits not captured as static DAG edges can be supplied as explicit release constraints. A constrained node starts at the later of its predecessor-ready time and its release timestamp, without adding $g^+_v$. Each release timestamp can be a fixed constant or an offset from a chosen signal node, so it shifts automatically when upstream durations change.

\paragraph{Why analytical MoE savings cannot be summed locally.}Under the linear model $\hat d(n) = \alpha n + \beta$, the slowest rank in an EP group takes roughly $\alpha n_{\max} + \beta$, dropping to $\alpha \bar n + \beta$ under ideal balancing. Writing the peak-to-mean token ratio as $\lambda = n_{\max}/\bar n$ gives a local per-layer reduction of $\eta = \alpha\bar n(\lambda-1)/(\alpha\lambda\bar n+\beta)$, which grows with routing skew $\lambda$ and increases at higher token loads as fixed overhead $\beta$ is amortized. In combined 1F1B, however, concurrent communication streams overlap expert MLPs and the critical path can shift to other operations, so per-layer reductions $\eta$ cannot simply be summed into step-time savings. Section~\ref{sec:case-power} therefore evaluates MoE load balancing with full-graph replay.

\section{Implementation details}\label{app:engineering}

\paragraph{Asynchronous C++ collector in EventTracker.}When online timeout monitoring is enabled, the training thread avoids blocking by pushing only (event name, device stream, sequence number) tuples into a bounded lock-free queue. A background C++ thread polls device-event completion every 10\,ms outside the Python GIL, pairs start and end events, and streams completed durations over a local socket to an out-of-process monitoring agent. For safety, unpaired intervals are marked incomplete, generation counters prevent reading reused event handles from earlier steps, and streams under execution-graph capture use separate pools from eager-mode streams. Because polling runs off the training thread, enabling this asynchronous mode on every step introduces negligible end-to-end step-time overhead in production (Section~\ref{sec:eval-cost}).

\paragraph{C Proxy and Rust Core in KernelTracker.}KernelTracker uses a thin native C Proxy to hook host callbacks and device activity buffers through the vendor Profiling Tools Interface. On non-collected steps, the launch callback returns immediately. During active collection iterations, it captures low-overhead Python call stacks and sends them---along with the correlation ID $\mathrm{cid}_k$ and host submission time $t^{\text{sub}}_k$---to the Rust Core. The Rust Core deduplicates these stacks and pairs them with GPU kernel intervals $[s_k, e_k]$ to resolve source locations, leaving unmatched low-level runtime activities unlabeled. For a KernelIR activity $k$ whose intra- and cross-stream device predecessors finish at $r^{\text{dev}}_k$, if $s_k > r^{\text{dev}}_k$ and host submission lags behind or arrives near $r^{\text{dev}}_k$, MGraph flags $[r^{\text{dev}}_k, s_k]$ as host-submission idle and links it to $k$'s call stack. In production, only selected head and tail ranks run periodic sampling by default, while all ranks switch synchronously to on-demand full-rank collection at iteration boundaries upon receiving a trigger signal.

\paragraph{Selective multiprocessing boundaries.}Worker processes inherit the read-only execution instance via OS copy-on-write, avoiding input copying, but worker outputs still pay inter-process serialization (pickling) cost. On a $\sim$1{,}000-rank step with one million events, parallelizing phases that build and return millions of small Python objects---such as raw event parsing or attaching MoE token counts to each graph node---is 59.8\%--71.2\% slower than single-process execution. MGraph therefore limits multiprocessing to read-only graph passes whose workers return only compact numeric arrays or scalar summaries.